%% file: rlef.tex
\PassOptionsToPackage{capitalise}{cleveref}
\documentclass[]{fairmeta}

\definecolor{aegeanblue}{HTML}{1F6FB2}

\usepackage{array}
\usepackage{tabularx}
\usepackage{wrapfig}
\usepackage{float}
\usepackage{listings}
\usepackage{needspace}
\lstdefinestyle{promptbody}{%
  basicstyle=\ttfamily\footnotesize,%
  breaklines=true,%
  breakatwhitespace=true,%
  columns=fullflexible,%
  keepspaces=true,%
}
\newtcblisting[auto counter]{PromptBox}[2][]{%
  breakable,enhanced,listing only,listing engine=listings,
  listing options={style=promptbody},
  colback=gray!6,colframe=gray!45,coltitle=white,colbacktitle=black!66,
  fonttitle=\bfseries\small,boxrule=0.5pt,arc=1.5pt,
  left=5pt,right=5pt,top=5pt,bottom=5pt,
  before skip=6pt,after skip=6pt,
  title={Prompt~\thetcbcounter: #2},
  title after break={Prompt~\thetcbcounter: #2 (continued)},
  #1,
}
\crefname{tcb@cnt@PromptBox}{prompt}{prompts}
\Crefname{tcb@cnt@PromptBox}{Prompt}{Prompts}

\input{math_commands.tex}

\title{RLEF: Reinforcement Learning from Ecosystem Feedback for LLM-Powered Industrial Retrieval}

\renewcommand\authorformat[2][]{\mbox{\sffamily\bfseries #2$^{#1}$}}
\author[1,*]{Ziwei Guan}
\author[1,*]{Shivani Modi}
\author[1]{Buyun Zhang}
\author[1]{Liang Luo}
\author[1]{Zhengyu Zhang}
\author[1]{Jingjing Zhang}
\author[1]{Tongyi Tang}
\author[1]{Maksym Omelchenko}
\author[1]{Abhinandan Kelgere Ramesh}
\author[1]{Hongnan Wang}
\author[2,1]{Wenqian Ye}
\author[1]{Junlan Lu}
\author[1]{Yang Cao}
\author[1]{Pan Chen}
\author[1]{Xinyue Zhu}
\author[1]{Xiao Liu}
\author[1]{Li Li}
\author[1]{Liquan Huang}
\author[2]{Aidong Zhang}
\author[1]{Wenlin Chen}
\author[1]{Qin Huang}
\author[1]{Ellie Dingqiao Wen}

\affiliation[1]{Meta Platforms, Inc.}
\affiliation[2]{University of Virginia}

\contribution[*]{Equal contribution}
\appto\contributionlist{\par\vspace{0.12cm}{\small\color{metablue}\texttt{\{\href{mailto:guanziwei@meta.com}{guanziwei}, \href{mailto:shivanimodi@meta.com}{shivanimodi}, \href{mailto:buyunz@meta.com}{buyunz}, \href{mailto:liangluo@meta.com}{liangluo}, \href{mailto:zhengyuzhang@meta.com}{zhengyuzhang}, \href{mailto:dwen@meta.com}{dwen}\}@meta.com}}}

\abstract{
Industrial recommendation systems increasingly use LLM-generated content as input, but the generators are still trained primarily with language-level objectives that ignore the retrieval outcomes their content induces. Attributed conversions appear to provide the missing supervision, but each conversion reflects a specific interaction. The resulting signal is sparse and does not generalize across the broader candidate set. We propose Reinforcement Learning from Ecosystem Feedback (RLEF), which combines attributed conversions with qualified off-loop engagement and turns them into a rank-based reward over the serving candidate index. For mobile app advertising on a major platform, we post-train an LLM generator with on-policy rollouts scored by the frozen production encoder and serving-time candidate index, rewarding profiles that rank feedback targets ahead of hard-negative competitors. Across five independent offline runs, RLEF improves recall@200 by $10.6\%$ over a strong reward-filtered distillation baseline. Reward-source controls show that ecosystem feedback supplies most of the gain, while evaluations with nine dense encoders show transfer beyond the training embedding space. We deployed in two stages. A first launch introduced the semantic-profile path with a zero-shot generator and lifted the App Ads topline metric by $2.1\%$ and conversion rate by $1.0\%$. A follow-up launch of the RLEF-trained generator, with an updated candidate ordering, added a further $2.79\%$ and $0.8\%$, respectively.
}

\date{\today}

\begin{document}

\maketitle
{\makeatletter\def\@makefntext#1{\noindent #1}\makeatother\footnotetext{Accepted to WSDM '27 Findings, Proceedings of the Twentieth ACM International Conference on Web Search and Data Mining (\url{https://doi.org/10.1145/3862322.3863742}). Extended version with supplementary appendices.}}

\section{Introduction}

Large language models (LLMs) are now embedded throughout industrial retrieval and recommendation stacks, where they rewrite queries, generate item descriptions and semantic features, and produce signals consumed by downstream retrievers and rankers~\citep{sunkara2026,solaris2026,drama2025,ftllm2026ads}. In our setting, the LLM does not retrieve or rank directly due to tight latency constraints and serving volumes. It maps item metadata into text that a frozen production encoder and index turn into retrieval decisions. Because the base generator is not optimized for downstream retrieval, text quality alone does not guarantee better recall or conversion. Closing this gap requires supervising the generator with the retrieval outcomes its text induces, which raises three challenges in advertising. First, the attribution pipeline captures only a sparse subset of conversions tied to recent ad impressions, all for items the system has already exposed~\citep{matelattice,jiang2019}. Second, generated descriptions need a scalar reward tied to target ranks in the production retrieval space. Third, the encoder and index are shared production components that remain fixed, so post-training can update only the generator.

\begin{figure}[t]
\centering
\includegraphics[width=\textwidth]{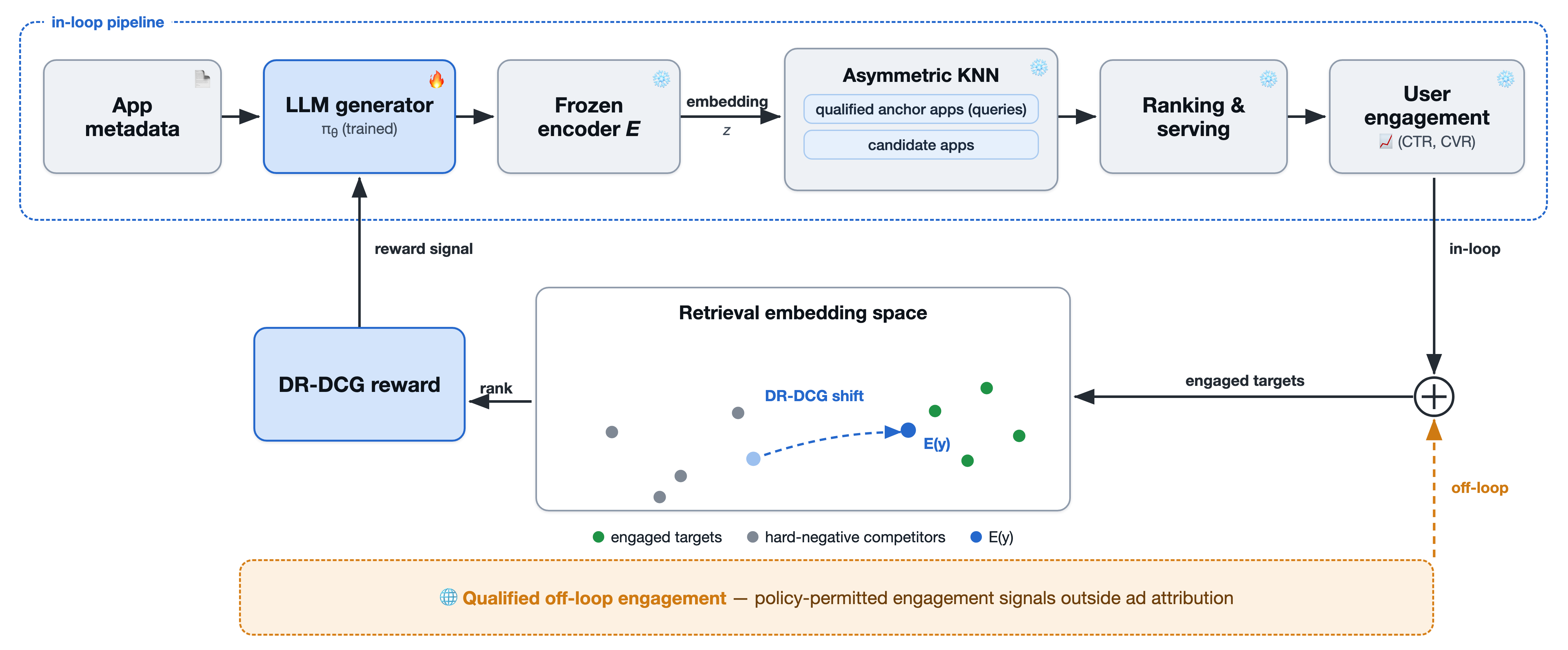}
\caption{RLEF training loop. The generator policy $\pi_\theta$ is updated, while the encoder $E$, asymmetric KNN index, and ranking stack remain frozen. DR-DCG (\Cref{eq:reward}) turns weighted target ranks into the scalar reward for Group Relative Policy Optimization (GRPO). The engagement arrows show how historical logs form the fixed target map used to score policy rollouts.}
\label{fig:rlef-loop}
\end{figure}

We introduce Reinforcement Learning from Ecosystem Feedback (RLEF), which addresses these challenges with the deployed retriever itself (\Cref{fig:rlef-loop}). To counter sparse attribution, it combines attributed conversions with qualified off-loop engagement (engagement signals used in accordance with applicable data policies outside ad attribution) into weighted target sets, which we call ecosystem feedback. To turn these outcomes into a learning signal, Dense Retrieval Discounted Cumulative Gain (DR-DCG) scores target ranks against hard-negative competitors in the frozen production embedding space. Because the encoder and index are fixed production components, on-policy rollouts update only the generator. Our contributions are:

\begin{enumerate}
    \item \textbf{RLEF turns a frozen production retriever into a verifiable RL environment.}
    RLEF post-trains the semantic-profile generator by scoring each output with the frozen encoder and serving-time candidate index used in deployment. The encoder, index, and ranking stack remain fixed, so RLEF deploys through the existing serving interface.

    \item \textbf{A reward computed from retrieval outcomes provides a principled alternative to learned reward models.}
    RLEF extends reinforcement learning with verifiable rewards (RLVR) from execution feedback in code generation and verifiable answers in mathematical reasoning to retrieval outcomes~\citep{gehring2025rlef,shao2024deepseekmath,deepseekr1}. Given the generated profile, ecosystem-feedback targets, frozen encoder, and serving-time candidate index, DR-DCG is fully determined by the resulting target ranks. The reward is reproducible and removes a learned proxy reward model, reducing one source of reward exploitation under repeated optimization~\citep{gao2023scaling}. Replacing DR-DCG with weighted cosine causes the largest component-level drop in the RLEF gain.

    \item \textbf{RLEF improves offline retrieval and deployed advertising outcomes.}
    Across five independent runs from the same fixed supervised fine-tuning (SFT) checkpoint, RLEF improves recall@200 by $10.6\%$ relative. The gain transfers to all nine dense encoders that supplied no training reward, suggesting that the generator learns retrieval-relevant profile changes that are not specific to the training encoder. In production, a first launch of the semantic-profile path with a zero-shot generator lifted the App Ads topline metric by $2.1\%$, and a follow-up launch of the RLEF-trained generator, with an updated candidate ordering, added a further $2.79\%$.
\end{enumerate}

\section{Related Work}
  \label{sec:related}
  \paragraph{LLMs in industrial retrieval.}
  Generative retrieval methods train models to produce item identifiers or semantic tokens directly~\citep{tay2022dsi,decao2021genre,wang2022nci,rajput2023recommender,geng2022recommendation,zhai2024hstu,liang2025generative}. They retrieve through generated identifiers or learned representation spaces. A second line uses LLMs as offline feature or embedding generators. LLM-as-encoder approaches fine-tune the LLM itself as a dense retriever~\citep{ma2024repllama}. DRAMA~\citep{drama2025} produces augmented text for dense-retriever training, while KAR~\citep{xi2024kar} supplies LLM-generated knowledge to a recommender. Deployed systems use LLM-derived semantic representations for ad retrieval~\citep{sunkara2026}, latent representation transfer for serving~\citep{solaris2026}, and advertiser-behavior prediction~\citep{ftllm2026ads}. RARE~\citep{rare2025} generates commercial-intent representations for real-time ad matching, and BAR~\citep{bar2025} incorporates bidding signals into retrieval. RLEF addresses a different interface. A natural-language generator feeds a fixed production encoder and learns from the resulting retrieval outcomes.

  \paragraph{Reinforcement learning against retrieval and downstream outcomes.}
  Reinforcement learning has been applied to text generators whose output feeds a downstream retrieval or prediction system, under several reward mechanisms. One group of methods optimizes search queries rather than items. Early work reformulates queries against a black-box search engine and rewards document recall~\citep{nogueira2017reformulation}. Doc2query expands documents with predicted queries for lexical retrieval~\citep{nogueira2019doc2query}. Recent methods optimize LLM query rewriters against reranker feedback for retrieval-augmented generation~\citep{rafe2024} or live retrieval metrics on production search engines~\citep{deepretrieval2025}. These methods share RLEF's generator--retriever optimization structure, where the generated profile plays the role of a query in our asymmetric retrieval. SAM-D2Q~\citep{samd2q2026} uses reinforcement learning to align document-side query generation with search demand and conversion in e-commerce search. A related line rewards a generator through a learned downstream model, as in RLPF, which scores user summaries by the accuracy of a frozen predictor~\citep{wu2025rlpf}. RLEF applies this structure to persistent app profiles in advertising retrieval. Its contribution is a reward over weighted targets built from attributed conversions and qualified off-loop engagement, scored by rank against the fixed production serving index. The same acronym also appears in code generation, where reinforcement learning from execution feedback rewards a policy with interpreter test results~\citep{gehring2025rlef}. Our feedback is a retrieval rank in a deployed production index rather than an execution trace.

  \paragraph{Attribution and reward in advertising.}
  Production attribution windows balance measurement with the data-freshness requirements of ranking and delivery~\citep{matelattice}, and delayed feedback is a classical modeling concern~\citep{chapelle2014delayed,yasui2020feedback}. Advertising experiments also show that attributed outcomes and incremental effects need not coincide~\citep{gordon2019comparison,johnson2017ghost}. Off-policy recommendation methods address a related dependence on logged exposure~\citep{chen2019topk,ma2020offpolicy}. RLEF leaves the attribution path unchanged and forms retrieval targets from attributed conversions together with qualified engagement observed outside that path.

  \paragraph{Reward design for LLM post-training.}
  RLEF extends post-training from human preferences and verifiable answers to retrieval outcomes~\citep{ouyang2022training,rafailov2023direct,rlaif2023,deepseekr1,shao2024deepseekmath}. LLM judges provide convenient dense rewards, though model-generated preferences can reflect model priors and miss properties of observed behavior~\citep{wang2023recagent,chen2026omnibehavior,abaskohi2026unpredictabenchbenchmarkevaluatingdistributional}. CoRe~\citep{core2026} trains a query rewriter from in-session behavior and scores rewrites with a deployed relevance model. Its feedback comes from documents shown in a search session. RLEF uses attributed and qualified off-loop outcomes, then computes reward directly from target ranks in a frozen production embedding space. In our ablations, reinforcement learning from AI feedback (RLAIF) rewards based on text quality, retrieval quality, or advertising value recover at most about a quarter of the ecosystem-feedback gain (\Cref{sec:ablation}), suggesting that model-generated preferences are not a sufficient substitute for observed retrieval outcomes in this setting.

\section{Environment Overview}
\label{sec:system-overview}

We first describe the deployed system that serves mobile app advertising on a major social platform. It serves as the environment for our reinforcement learning. Its task is to retrieve ads related to apps that a user has engaged with. The LLM acts as an offline semantic transformation layer. It rewrites heterogeneous store metadata into a compact app profile, but it does not retrieve, rank, or serve ads directly.

The system follows four stages. First, an existing affinity pipeline maps policy-permitted engagement signals into weighted query anchors for each user. Second, the generator rewrites each anchor app's metadata into a structured semantic profile. Third, the frozen production encoder embeds the profiles, and nearest-neighbor search retrieves candidates from the serving-time candidate index. Finally, the online path reads materialized candidates, applies the existing targeting and eligibility logic, and passes the result to the ranking stack. The following example illustrates the representation passed between these stages.

\begin{tcolorbox}[
  breakable,
  enhanced,
  colback=white,
  colframe=black!55,
  coltitle=white,
  colbacktitle=black!66,
  fonttitle=\bfseries\small,
  fontupper=\small,
  boxrule=0.5pt,
  arc=1.5pt,
  left=5pt,
  right=5pt,
  top=4pt,
  bottom=4pt,
  before skip=6pt,
  after skip=6pt,
  title={Illustrative Retrieval Trace}
]
\begin{tabularx}{\linewidth}{@{}>{\bfseries}p{0.28\linewidth}X@{}}
Store metadata &
Fitness app for booking classes, viewing schedules, and managing membership and payment information. \\[6pt]

Generated profile &
\textbullet\ Fitness class booking and scheduling \newline
\textbullet\ Membership and payment management \newline
\textbullet\ Class schedules and availability \\[6pt]

Embedding &
The frozen encoder maps the generated profile into the production embedding space. \\[6pt]

Retrieval &
Nearest-neighbor search returns semantically related candidates from the serving index.
\end{tabularx}
\end{tcolorbox}
The complete generation prompt appears as \Cref{prompt:generation} in \Cref{app:walkthrough}.

\paragraph{Offline representation layer.}
App-store metadata is written for human discovery. It mixes product function with promotional language, release notes, and inconsistent formatting. Embedding the raw text makes these presentation choices part of the retrieval representation. The generator is instructed to produce three concise bullets that state the app's core function, distinguishing features, and supported use cases. The output is plain text, so engineers can inspect it, while the fixed schema gives the encoder a stable input interface.

Profile generation and embedding run asynchronously. Stored profiles can be reused until the source metadata or generator checkpoint changes. The frozen encoder maps each current profile into the production embedding space. Keeping both generator inference and embedding computation in this layer removes them from the latency-critical request path.

\paragraph{Candidate materialization.}
Apps from qualified engagement signals serve as query anchors. The retrieval pipeline embeds each anchor profile and searches the same candidate index used by serving. It combines semantic proximity with the user's affinity for the anchor, merges results across anchors, and materializes the highest-scoring candidates for online use.

Query and candidate membership are deliberately asymmetric. A qualified app can supply evidence about a user's interests even when that app is absent from the candidate index. It remains useful as a query anchor, while every retrieved result must belong to the serving-time candidate index. This distinction preserves behavioral evidence without changing serving eligibility.

\paragraph{Online serving.}
At request time, the system reads the latest materialized candidates, applies the established targeting and eligibility filters, and sends the surviving candidates to the ranking stack. Neither the LLM nor the embedding encoder executes synchronously. The architecture adds semantic retrieval through the same candidate-store interface already consumed by online serving.

\paragraph{Learning boundary.}
The frozen encoder and candidate index form the training boundary between generation and retrieval. RLEF updates the generator while holding the encoder, retrieval implementation, candidate index, and ranking stack fixed. Training, primary offline evaluation, and deployment all rank against the same serving-time candidate index. The generator therefore learns the representation consumed by the deployed retriever, without a separate training catalog or a learned surrogate environment.

\section{Retrieval Architecture}
\label{sec:retrieval}

The retrieval architecture combines three components: user-item affinity, LLM-based semantic-profile generation, and nearest-neighbor retrieval in the frozen production embedding space.

\paragraph{User-item affinity.}
The first stage maps each user $u$ to qualified anchor apps from existing engagement signals. Event types express different levels of intent, and recent events better represent current interests. Let $\mathcal{E}_{u,a}$ denote the qualified events between user $u$ and app $a$, meaning the engagement signals admitted by the existing retrieval pipeline in accordance with applicable data policies. We define
\begin{equation}
V(u,a)=\sum_{e\in \mathcal{E}_{u,a}} w_e\eta^{x_e},
\end{equation}
where $w_e\in(0,1]$ is the event-type weight, $x_e$ is the event age in days, and $0<\eta<1$ is the temporal discount. The resulting affinity determines how strongly app $a$ acts as an anchor for user $u$.

Affinity is combined with app-level semantic similarity, measured by the cosine similarity between anchor and candidate embeddings in \Cref{eq:score}. The two play different roles. Affinity identifies which anchors carry the strongest evidence for a user. The embedding space identifies which serving candidates are related to each anchor. Multiplying the terms preserves both the strength of the user's behavior and the semantic fit of the candidate.

\paragraph{LLM-generated semantic profiles.}
For each anchor app, the generator receives its name, category, and store description. The fixed instruction in \Cref{prompt:generation} requests three bullets. We concatenate the generated profile into $y_a$ and encode anchors and candidates as
\begin{equation}
\mathbf{q}_a=E(y_a),\qquad \mathbf{c}_a=E(m_a),\qquad \mathbf{q}_a,\mathbf{c}_a\in\mathbb{R}^{d},
\end{equation}
where $E$ is the frozen production encoder. Query anchors are embedded from generated semantic profiles, while candidate apps are embedded from raw store metadata $m_a$. Candidate embeddings stay fixed throughout post-training, including for apps that also serve as query anchors.

\begin{wrapfigure}{r}{0.40\textwidth}
\centering
\includegraphics[width=0.40\textwidth]{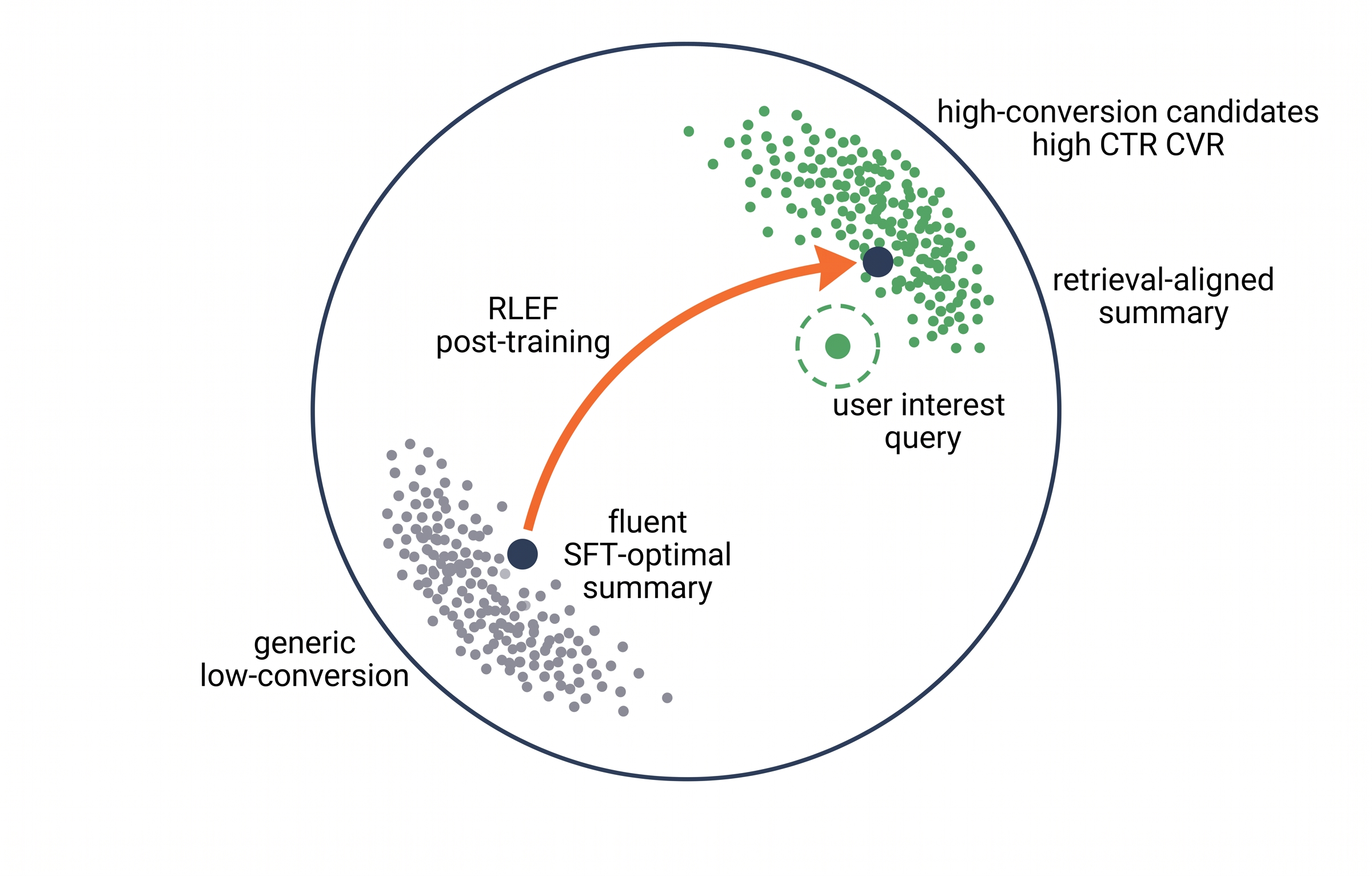}
\caption{Mismatch between text and retrieval quality in the frozen embedding space. A well-written profile may remain distant from candidates supported by later engagement.}
\label{fig:zg-disconnect}
\vspace{-0.8em}
\end{wrapfigure}

The profile is an intermediate retrieval representation, not advertising copy. Its value is not how well it reads but where the encoder places it relative to relevant candidates (\Cref{fig:zg-disconnect}). Because the encoder turns text into position, word choices have geometric consequences. Generic category language collapses distinct apps into overlapping regions, while a concrete statement of function or use case separates candidates that raw metadata leaves ambiguous. The structured three-bullet schema concentrates these distinctions in text that remains readable and debuggable, so the representation is both effective for the encoder and inspectable by engineers.

Supervised fine-tuning improves the output schema and initializes the generator with profiles selected for retrieval quality, but its token-level imitation objective does not directly optimize the candidate ordering induced by each sampled profile. RLEF supplies this direct supervision by scoring each rollout with the retrieval outcome it produces in the frozen production space.

\paragraph{Asymmetric nearest-neighbor retrieval.}
Let $\mathcal{Q}$ denote the qualified anchor apps derived from qualified engagement signals, and let $\mathcal{C}$ denote the serving-time candidate index. The architecture does not require $\mathcal{Q}=\mathcal{C}$ or $\mathcal{Q}\subseteq\mathcal{C}$. An app can provide a query representation without being retrievable itself. Every returned candidate belongs to $\mathcal{C}$:
\begin{align*}
\mathcal{Q} &= \{a \mid \exists u,\;V(u,a)>0\},\\
\operatorname{Retrieve}(a) &\subseteq \mathcal{C}
\qquad \forall a\in\mathcal{Q}.
\end{align*}

For each anchor $a_{\mathrm{anchor}}$, nearest-neighbor search ranks candidates in $\mathcal{C}$ by cosine similarity. The score contributed to candidate $a_{\mathrm{cand}}$ is
\begin{equation}\label{eq:score}
S(u,a_{\mathrm{anchor}},a_{\mathrm{cand}})
=
V(u,a_{\mathrm{anchor}})
\frac{
\mathbf{q}_{a_{\mathrm{anchor}}}\cdot \mathbf{c}_{a_{\mathrm{cand}}}
}{
\|\mathbf{q}_{a_{\mathrm{anchor}}}\|\,\|\mathbf{c}_{a_{\mathrm{cand}}}\|
}.
\end{equation}
The pipeline merges candidate records from the user's anchors and retains the highest scores for downstream serving. The first factor carries user-specific behavioral evidence. The second carries app-level semantic compatibility.

\paragraph{Why the encoder remains frozen.}
The encoder defines a shared embedding contract for the serving index and downstream consumers. Fine-tuning it as a dense retriever~\citep{ma2024repllama} would couple generator training to candidate re-embedding, index migration, and compatibility management~\citep{sculley2015debt,hu2022backwardcompat}. A fixed encoder also lets retrieval changes be attributed to the generated profile rather than to a moving embedding space.

\section{Reinforcement Learning from Ecosystem Feedback}
\label{sec:reward-env}
RLEF post-trains the semantic-profile generator against the retrieval result produced by its text. The method does not require gradients through the encoder or index. It samples complete profiles, evaluates them with the deployed retriever, and uses their relative outcomes to update the policy.

\paragraph{Environment.}
The frozen production encoder $E$ and the same serving-time candidate index $\mathcal{C}$ used online define the non-differentiable environment. $\mathcal{C}$ is fixed throughout each training run to ensure reward consistency. For a seed app $a$, the generator produces a semantic profile $y$. The encoder maps it to $E(y)$, and nearest-neighbor search over $\mathcal{C}$ determines the candidate ordering. RLEF updates only $\pi_\theta(y\mid a)$. The encoder, candidate representations, retrieval implementation, and downstream ranking stack remain fixed (\Cref{fig:rlef-loop}).

Each rollout uses the text and candidate ordering that deployment would consume. A policy improvement can therefore be deployed by regenerating profiles, without a new reward model or a parallel retrieval stack.

\paragraph{Ecosystem feedback targets.}
RLEF constructs ecosystem feedback from two existing outcome channels. Attributed conversions are outcomes linked to the advertising path under the platform's attribution rules. Qualified off-loop engagement consists of engagement signals used in accordance with applicable data policies and user privacy controls outside the ad attribution path. We combine these aggregated signals before forming app-level retrieval targets. RLEF does not alter the attribution window or the online measurement system.

A \emph{seed app} is an app that a user engaged with during an earlier time window and for which the generator produces a profile. We aggregate subsequent events at the $\langle$user, seed app, candidate app, event type$\rangle$ level. We deduplicate events at day granularity and apply fixed event-type weights. Within each user--seed pair, we L1-normalize the target contributions before summing them across users for each seed--target pair. We retain the 50 highest-weight targets per seed and renormalize their weights to sum to one. Seeds with no positive target mass are excluded. The reward drops targets absent from $\mathcal{C}$ and the seed itself, then renormalizes the remaining weights to sum to one.

The generator never receives a user's history or attributes. Its input remains the seed app's store metadata. User-level events are used only to aggregate an app-level target map. Reward depends on how the profile ranks those aggregated targets in the fixed candidate ordering.

\paragraph{Rank-based retrieval reward.}
A direct cosine objective pulls the profile toward target embeddings but does not measure whether those targets outrank nearby competitors. In preliminary experiments, base-model generations already achieved a mean engagement-weighted target cosine similarity of $0.75$, providing limited separation for post-training. Retrieval is determined by ordering, so RLEF scores the ordering itself. Let $\mathcal{C}_a=\mathcal{C}\setminus\{a\}$ denote the candidate index with seed app $a$ excluded, $\mathcal{T}_a=\{t_1,\ldots,t_{n_a}\}\subseteq\mathcal{C}_a$ the targets of $a$ with weights $w_j$ summing to one, and $\mathcal{N}_a=\mathcal{C}_a\setminus\mathcal{T}_a$. Ranking $\mathcal{C}_a$ by cosine similarity to $E(y)$ yields the candidate ordering $(c_1,\ldots,c_{|\mathcal{C}_a|})$ produced by the deployed retriever. We call its weighted discounted gain Dense Retrieval Discounted Cumulative Gain (DR-DCG):
\begin{equation}
\label{eq:reward}
r_{\mathrm{DR\text{-}DCG}}(a, y)
\;=\;
\sum_{k=1}^{|\mathcal{C}_a|} \frac{g_a(c_k)}{\log_2(k+1)}, \qquad
g_a(c) =
\begin{cases}
w_j, & c = t_j \in \mathcal{T}_a,\\
0, & c \in \mathcal{N}_a.
\end{cases}
\end{equation}
DR-DCG assigns gain to feedback targets and discounts each gain by rank. The form is standard discounted cumulative gain, with engagement-weighted gains and a logarithmic rank discount, computed over the frozen serving index. Non-target candidates contribute zero. Those ranked near the generated profile act as hard-negative competitors by pushing targets to lower positions. They arise directly from the serving index; RLEF does not mine or sample a separate negative pool.

We write $r(a,y)=r_{\mathrm{DR\text{-}DCG}}(a,y)$ below. Let $\mathcal{A}$ denote the seed-app set used for post-training, and let $p_{\mathcal{A}}$ be its sampling distribution. The retrieval objective is
\begin{equation}
J(\theta) \;=\; \mathbb{E}_{a \sim p_{\mathcal{A}}}\; \mathbb{E}_{y \sim \pi_\theta(\cdot \mid a)}\big[\, r(a, y) \,\big].
\end{equation}
This is a single-step contextual bandit whose action is the complete semantic profile. Every rollout is scored against the same serving-time candidate index. Because the environment is fixed within an experiment, reward differences within a seed group come from the generated profiles.

\paragraph{Reward calibration and output controls.}
We normalize the DR-DCG score against a fixed reference distribution:
\begin{equation}
z(a,y)=\operatorname{clip}\!\left(
\frac{r(a,y)-\mu_0}{\max(\sigma_0,10^{-3})},
-10,10
\right).
\end{equation}
We set $\mu_0=0.0682$ and $\sigma_0=0.012$, estimated once from base-model generations on a fixed 256-app calibration set (seed 42). We share these constants across all training runs. Mean-centering the group advantage already removes the absolute reward level. Fixed-reference scaling instead calibrates DR-DCG relative to the output penalties and makes the $z=10$ clipping threshold consistent across seed apps and runs.

Let $p_{\mathrm{rep}}(y)$ denote the fraction of trigrams that occur more than once, $n_{\mathrm{word}}(y)$ the word count, and $n_{\mathrm{bullet}}(y)$ the bullet count. The output penalty is
\begin{equation}
\begin{aligned}
P_{\mathrm{out}}(y)={}&
\lambda_{\mathrm{rep}}p_{\mathrm{rep}}(y)
+\lambda_{\mathrm{len}}
\frac{\max(0,n_{\mathrm{word}}(y)-W_{\max})}{W_{\max}}\\
&+\lambda_{\mathrm{fmt}}
\mathbf{1}[n_{\mathrm{bullet}}(y)\ne3]
+1.5\max(0,n_{\mathrm{bullet}}(y)-3),
\end{aligned}
\end{equation}
where $(\lambda_{\mathrm{rep}},\lambda_{\mathrm{len}},\lambda_{\mathrm{fmt}})=(0.5,0.15,1.0)$ and $W_{\max}=80$ is the word cap. These penalties constrain generation length and format while leaving DR-DCG as the retrieval signal. The calibrated reward used for policy optimization is
\[
R(a,y)=z(a,y)-P_{\mathrm{out}}(y).
\]

\paragraph{On-policy post-training.}
We optimize $\pi_\theta$ using Group Relative Policy Optimization (GRPO)~\citep{shao2024deepseekmath}. For each seed app, the policy samples $G=8$ candidate profiles. Each optimizer step, after gradient accumulation, processes 32 seed apps and their 256 rollouts. We set $\epsilon=0.2$, $\beta=0.04$, and the maximum completion length to $110$ tokens. The frozen SFT checkpoint serves as the reference policy. Let $R_i=R(a,y_i)$ denote the calibrated reward for profile $y_i$. We use the Dr.~GRPO variant~\citep{drgrpo2025}, with the mean-centered group advantage
\begin{equation}
\label{eq:grpo-advantage}
\hat{A}_i = R_i - \bar{R}, \qquad \bar{R} = \frac{1}{G}\sum_{j=1}^{G} R_j.
\end{equation}
Unlike standard GRPO~\citep{shao2024deepseekmath}, we do not divide by the within-group reward standard deviation. DR-DCG variance differs across seed apps because their target weights and competing candidates differ. Mean centering preserves the direction and magnitude of each within-group contrast without amplifying low-variance groups. Let $\pi_{\theta_{\mathrm{old}}}$ denote the rollout policy, and define the per-token probability ratio as
\begin{equation*}
\rho_{i,t}(\theta)
=
\frac{\pi_\theta(y_{i,t}\mid a,y_{i,<t})}
{\pi_{\theta_{\mathrm{old}}}(y_{i,t}\mid a,y_{i,<t})}.
\end{equation*}
The token-level surrogate is
\begin{equation*}
s_{i,t}(\theta)
= \min\!\left\{
\rho_{i,t}(\theta)\hat{A}_i,
\operatorname{clip}\!\left(\rho_{i,t}(\theta),1{-}\epsilon,1{+}\epsilon\right)\hat{A}_i
\right\}.
\end{equation*}
The policy is updated using this surrogate with KL regularization against the frozen reference policy $\pi_{\text{ref}}$:
\begin{equation}
\label{eq:grpo}
\mathcal{L}(\theta)
=
\frac{1}{G L_{\max}^{\mathrm{gen}}}
\sum_{i=1}^{G}
\sum_{t=1}^{|y_i|}
\left[
s_{i,t}(\theta)-\beta D_{\mathrm{KL},i,t}
\right],
\end{equation}
where $L_{\max}^{\mathrm{gen}}=110$ is the fixed maximum completion length and $D_{\mathrm{KL},i,t}$ is the per-token KL estimate. We maximize $\mathcal{L}$ with respect to $\theta$. The KL term regularizes policy distance from the reference checkpoint. The group-relative advantage supplies the learning signal: profiles that rank the seed's targets better than other samples from the same policy receive positive weight.

\paragraph{Serving.}
After post-training, the generator refreshes app profiles through the offline pipeline. The frozen encoder embeds those profiles, nearest-neighbor retrieval materializes candidates from $\mathcal{C}$, and online serving consumes them through the same interface as before. RLEF adds no LLM inference to the request path and requires no change to the downstream ranker.

\section{Experiments}

We evaluate the method and system in four parts. Offline retrieval experiments measure whether RLEF improves the target ranking produced by the frozen production retriever. Text and transfer evaluations test whether the change is visible beyond the reward encoder and whether the profiles remain useful as text. Component controls identify which training decisions produce the retrieval gain. Two online A/B tests evaluate our staged deployment, first with the zero-shot semantic-profile path and then with the RLEF-trained generator.

The primary offline comparison runs RLEF five times from the same fixed SFT checkpoint. This holds the initialization, data, reward construction, and optimization recipe fixed while varying post-training randomness. Reward-source controls and all component ablations except the initialization ablation follow the same protocol. We use \emph{full post-training checkpoint} for a checkpoint obtained after supervised fine-tuning and RLEF.

\subsection{Experimental Setup}
\label{sec:setup}

\paragraph{Generator and supervised initialization.}
The profile generator is an open-weight instruction-tuned LLM. We initialize it by reward-filtered distillation from a much larger open-weight teacher LLM. For each of 1,000 seed apps, the teacher generates eight candidates in the production three-bullet schema. We retain the five candidates with the highest DR-DCG scores, then select three by farthest-point sampling in the production embedding space. This procedure yields 3,000 supervised examples. This initialization is itself rejection-sampling fine-tuning with the DR-DCG reward on teacher samples, so the RLEF-versus-SFT gap measures what on-policy optimization adds beyond reward-filtered imitation. Fine-tuning uses completion-only loss for two epochs, a learning rate of $10^{-5}$, batch size 64, and maximum sequence length 4,096. Masking prompt tokens concentrates the gradient on the target bullets because the shared instruction accounts for about 97\% of the sequence. \Cref{app:sft} gives the full prompt and serving configuration.

\paragraph{Training targets and environment.}
We join attributed conversions with qualified off-loop engagement and aggregate them into the weighted targets described in \Cref{sec:reward-env}. Fixed event-type weights represent relative intent strength. Per-user normalization, cross-user aggregation, top-50 truncation, and renormalization produce each seed's target portfolio. Target and candidate embeddings are computed with the frozen production encoder. Reward computation, primary evaluation, and online serving use the same serving-time candidate index.

\paragraph{Data splits.}
RLEF training draws from a pool of tens of thousands of seed apps. Evaluation uses a disjoint held-out pool, and primary evaluation uses a fixed random sample of it. The 1,000 SFT seed apps are disjoint from both. Training and evaluation targets come from non-overlapping time windows, with evaluation targets drawn from the later window.

\paragraph{Retrieval evaluation.}
For each held-out seed app, we greedily generate a profile, embed it with the production encoder, and retrieve from the serving candidate index. Recall@200 is the engagement-weighted fraction of the seed's targets found among the first 200 candidates. The 200 cutoff matches the deployed KNN depth ($K=200$). Target weights sum to one within each seed, and we exclude the seed app itself from the retrieved list when present. We also evaluate recall at earlier cutoffs, nDCG@200, and mean reciprocal rank. Retrieval supplies a candidate set to the ranking stack, so the cutoff recalls and nDCG@200 are the operative metrics, and mean reciprocal rank is reported alongside them. Raw store metadata tests whether generation improves on directly embedding the source description. The candidate index embeds these same descriptions, so the raw arm queries in-distribution text while generated profiles do not. A static popularity ranking calibrates how much of weighted recall comes from head-item coverage.

\paragraph{Text and transfer evaluation.}
An independent open-weight LLM judge from a different model family than the SFT teacher compares anonymized profiles against the source metadata. We evaluate 500 apps for each of two model pairs, in both candidate orders, on specificity, retrieval relevance, format, and overall quality. The protocol yields 8,000 judge calls. Separately, we embed the same profiles and candidates with dense encoders that never supply training reward. These evaluations distinguish a transferable change in the generated text from one visible only in the production encoder's geometry. \Cref{app:judge,app:dense-encoder-transfer} give the prompts, decoding settings, and additional diagnostics.

\paragraph{Reproducibility scope.}
The reported experiments use the public DRAMA encoder~\citep{drama2025} with a serving candidate index and engagement logs that are not public. We specify the RLEF objective, reward calibration, target aggregation, output controls, and optimization settings needed to instantiate the method with another generator, encoder, candidate corpus, and interaction dataset. All business-specific parameters are held fixed across the reported comparisons. \Cref{sec:reward-env} defines the environment and the DR-DCG reward, \Cref{app:sft} gives the supervised recipe, and \Cref{app:reward} gives the reward construction and the output penalties. RLEF runs GRPO~\citep{shao2024deepseekmath} with Dr.~GRPO advantage scaling and a z-score clip of $10$. We use AdamW with a learning rate of $10^{-5}$, a constant schedule after five warmup steps, one policy iteration per rollout batch, and gradient accumulation of $8$. Training uses bfloat16, data parallelism, and gradient checkpointing for $150$ optimizer steps. We sample at temperature $1.3$ with top-p $0.95$ and top-k $64$. The five independent runs use random seeds $872$, $135$, $712$, $788$, and $552$.

\subsection{Offline Retrieval Results}
\label{sec:post-training}

The DR-DCG reward and primary recall@200 evaluation use the frozen DRAMA encoder and serving-time candidate index that define the deployed retrieval contract. Training and evaluation use disjoint seed apps, with evaluation targets drawn from a later time window. RLEF also improves recall with all nine transfer encoders in \Cref{tab:dense-encoder-transfer}, none of which is used to compute the training reward. The tail diagnostic below evaluates performance after removing the most-engaged apps and renormalizing the remaining target weights.

\begin{figure}[t]
\centering
\includegraphics[width=0.76\textwidth]{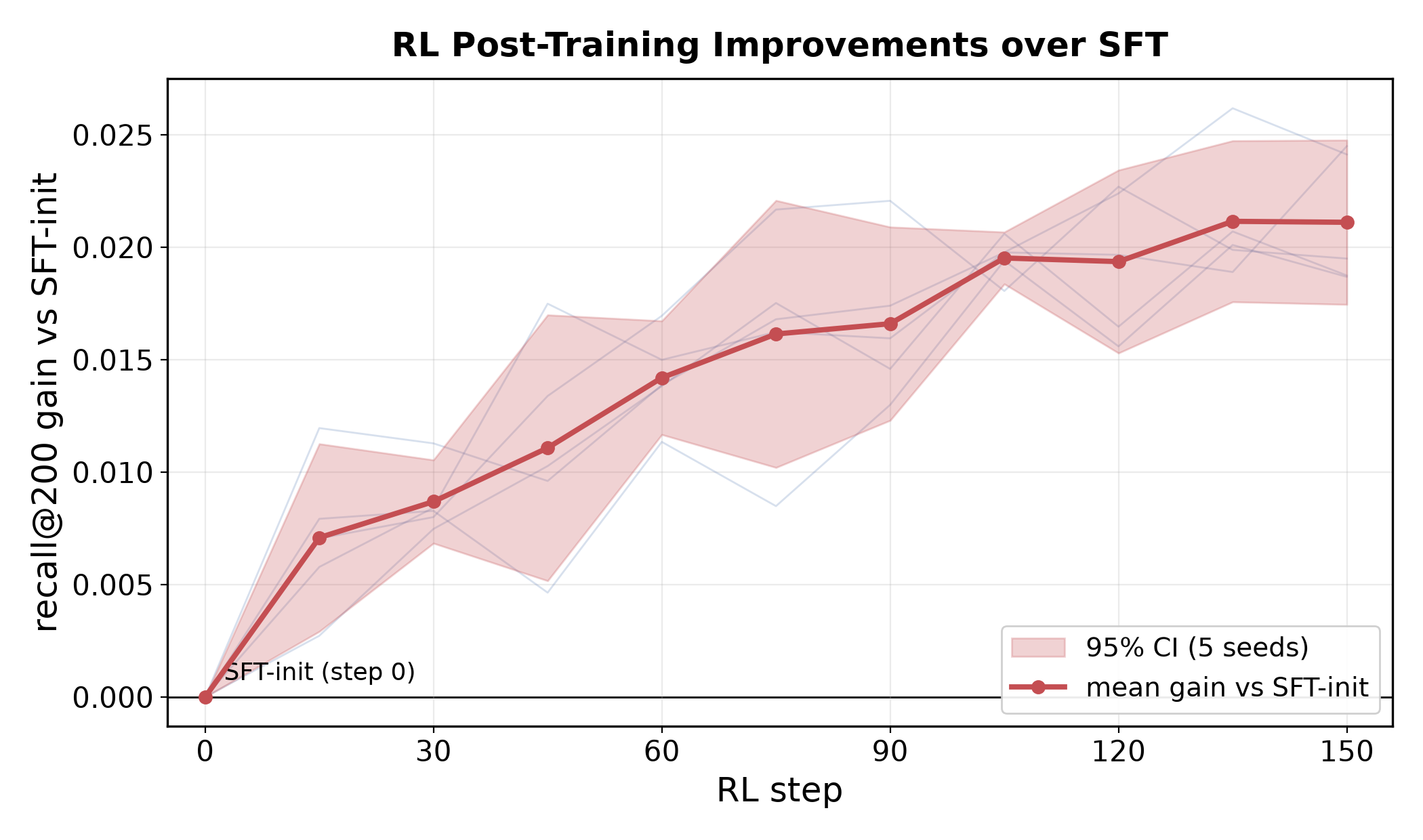}
\caption{Recall@200 gain over the fixed SFT checkpoint during RLEF training. The solid line shows the five-run mean, background lines show individual runs, and the band shows pointwise 95\% CI across five runs.}
\label{fig:recall-curve}
\end{figure}

\paragraph{Primary result.}
Across five independent runs from the fixed SFT checkpoint, RLEF improves mean recall@200 by $10.6\%$ relative. Mean recall@200 is $0.221 \pm 0.003$, one standard deviation across runs, and every run improves at the final checkpoint (\Cref{tab:five-seed}). The gain appears early, grows through training, and remains at the end of the schedule (\Cref{fig:recall-curve}).

\begin{table}[t]
\centering
\caption{Final recall@200 for five RLEF runs initialized from the same SFT checkpoint ($0.19977$). Every seed improves; the summary uses unrounded values.}
\label{tab:five-seed}
\begin{tabular}{@{}lrr@{}}
\toprule
Seed & \shortstack{Recall\\@200} & \shortstack{$\Delta$ vs.\\SFT} \\
\midrule
872 & 0.219 & $+0.019$ \\
135 & 0.224 & $+0.024$ \\
712 & 0.219 & $+0.019$ \\
788 & 0.224 & $+0.024$ \\
552 & 0.218 & $+0.019$ \\
\midrule
Mean $\pm$ std & $0.221 \pm 0.003$ & $+0.021 \pm 0.003$ \\
\bottomrule
\end{tabular}
\end{table}

\paragraph{Sensitivity to SFT retraining.}
Five independent SFT retrainings yield $0.2004 \pm 0.0024$ recall@200, with range $[0.1980, 0.2044]$. Relative to this retrained-SFT mean, the RLEF mean gains $0.0205$ absolute and $10.2\%$ relative. The primary $10.6\%$ comparison holds the SFT checkpoint fixed across all five RLEF runs, isolating post-training randomness.

\paragraph{The gain spans the ranked list.}
\Cref{tab:offline-retrieval} shows that RLEF improves recall at every evaluated cutoff, along with nDCG@200 and mean reciprocal rank over the base checkpoint. RLEF also exceeds raw store metadata at every recall cutoff and on nDCG@200. Raw metadata has slightly higher mean reciprocal rank ($0.087$ versus $0.085$). The improvement therefore extends beyond recall@200, and generation contributes beyond embedding the source description unchanged.

DR-DCG discounts every feedback target by rank, whereas recall@$k$ measures target mass within a cutoff and mean reciprocal rank weights only the first target. Gains across all four cutoffs and nDCG@200 show that improvement spans the ranked list rather than concentrating at $k{=}200$. Raw metadata keeps a small edge on mean reciprocal rank because its queries match the candidate-index text distribution.

\begin{table}[t]
\centering
\caption{Held-out retrieval with the frozen production encoder. Base is the generator before SFT and RLEF, and RLEF averages five full post-training checkpoints. Both use generated profiles, Raw embeds store metadata, and Popularity returns the same head-item list for every seed.}
\label{tab:offline-retrieval}
\begin{tabular*}{\textwidth}{@{\extracolsep{\fill}}lcccc@{}}
\toprule
Metric & Base & RLEF & Raw & Popularity \\
\midrule
Recall@10  & 0.030 & 0.038 & 0.036 & 0.037 \\
Recall@50  & 0.083 & 0.101 & 0.095 & 0.112 \\
Recall@100 & 0.125 & 0.149 & 0.140 & 0.166 \\
Recall@200 & 0.186 & 0.221 & 0.203 & 0.239 \\
nDCG@200   & 0.060 & 0.072 & 0.068 & 0.069 \\
MRR        & 0.074 & 0.085 & 0.087 & 0.043 \\
\bottomrule
\end{tabular*}
\end{table}

The static popularity ranking attains the highest recall at cutoffs 50--200 on the unmodified evaluation set, reaching $0.239$ against $0.221$ for the RLEF mean at recall@200, because engagement-weighted recall assigns substantial mass to head apps. It returns the same list for every seed and contains no seed-specific semantic signal, and it trails RLEF on both order-sensitive metrics, nDCG@200 ($0.069$ against $0.072$) and mean reciprocal rank ($0.043$ against $0.085$). We remove the 500 most-engaged apps, identified from training data, and renormalize the remaining target weights. On this tail diagnostic, popularity recall@200 is $0$, while recall increases from $0.2253$ for the base checkpoint to $0.2733$ for one full post-training checkpoint. The paired gain is $0.0480$, with a 95\% bootstrap confidence interval of $[0.0422, 0.0538]$. The five-run comparison above separately isolates the effect of RLEF.

\paragraph{Attributed-conversion and distribution checks.}
The retrieval gain persists when evaluation is restricted to attributed conversions. Recall@200 improves by $22.5\%$ relative to the base checkpoint, from $0.0399$ to $0.0489$. The paired absolute difference is $0.0090$, with a 95\% bootstrap confidence interval of $[0.0056, 0.0123]$. Full post-training increases normalized unique-candidate coverage from $1.00$ to $1.05$ and reduces Gini from $0.564$ to $0.546$. The top-$1\%$ share remains nearly unchanged ($0.020$ to $0.021$). \Cref{app:additional-offline} gives the diagnostic details.

\subsection{Profile Quality and Encoder Transfer}
\label{sec:text-transfer}

\paragraph{Transfer across dense encoders.}
RLEF computes reward only in the fixed DRAMA embedding space~\citep{drama2025}. We test transfer by re-embedding the same profiles and candidates with nine dense encoders that were never used for training. The collection spans several model families, training objectives, parameter scales, and embedding dimensions. We recompute nearest-neighbor retrieval on the full held-out seed pool and compare RLEF with SFT within each encoder.

\begin{table}[H]
\centering
\caption{Recall@200 after re-embedding the same profiles and candidates. Transfer encoders were unused for reward training, and DRAMA is the training-encoder control. Gain is RLEF minus SFT, and recovery divides the mean absolute gain by DRAMA's. Values average five runs on the full held-out pool, which has higher SFT recall than the primary evaluation sample.}
\label{tab:dense-encoder-transfer}
\begin{tabular}{@{}>{\raggedright\arraybackslash}p{0.34\textwidth}cccc@{}}
\toprule
Encoder & \shortstack{Gain\\(abs.)} & \shortstack{Gain\\(rel.)} & \shortstack{Abs.\\rec.} & \shortstack{Positive\\runs} \\
\midrule
e5-large-v2~\citep{wang2022e5} & $+0.0168$ & $8.5\%$ & $80\%$ & 5/5 \\
embeddinggemma-300m~\citep{embeddinggemma} & $+0.0163$ & $6.6\%$ & $78\%$ & 5/5 \\
bge-m3~\citep{chen2024bgem3} & $+0.0152$ & $7.6\%$ & $72\%$ & 5/5 \\
mxbai-embed-large~\citep{mxbai2024} & $+0.0153$ & $6.9\%$ & $72\%$ & 5/5 \\
bge-large-en-v1.5~\citep{xiao2023cpack} & $+0.0148$ & $6.6\%$ & $70\%$ & 5/5 \\
multilingual-e5-large~\citep{wang2022e5} & $+0.0136$ & $6.6\%$ & $65\%$ & 5/5 \\
nomic-embed-v1.5~\citep{nussbaum2024nomic} & $+0.0096$ & $4.5\%$ & $45\%$ & 5/5 \\
qwen3-embedding-0.6b~\citep{qwen3embedding} & $+0.0088$ & $4.3\%$ & $42\%$ & 5/5 \\
mpnet-base-v2~\citep{song2020mpnet} & $+0.0086$ & $4.6\%$ & $41\%$ & 5/5 \\
\midrule
DRAMA production control & $+0.0211$ & $10.0\%$ & $100\%$ & 5/5 \\
\bottomrule
\end{tabular}
\end{table}

RLEF improves recall for all nine transfer encoders in every run, yielding 45 positive comparisons (\Cref{tab:dense-encoder-transfer}). Relative gains range from $4.3\%$ to $8.5\%$, compared with $10.0\%$ for DRAMA. The transfer encoders recover $41\%$ to $80\%$ of DRAMA's absolute gain. The learned profile changes remain useful outside the embedding space that supplied training reward. \Cref{tab:dense-encoder-full} reports relative-recovery and across-run variance diagnostics.

\paragraph{Generated text quality.}
Retrieval reward does not by itself measure whether a profile is readable, grounded, or structurally consistent. The independent judge therefore compares the base, SFT, and RLEF profiles against the same store metadata. Supervised fine-tuning improves all four dimensions over the base model (\Cref{tab:judge-pairwise}). RLEF then improves specificity and retrieval relevance beyond SFT, the dimensions most directly connected to semantic retrieval. Its overall score is $103.4$, with a 95\% confidence interval of $[99.5, 107.4]$ that includes parity.

The judge prefers SFT on format compliance after RLEF, although RLEF profiles remain compatible with the plain-text production interface. The output penalties control length and extra bullets but do not preserve the judge's format score. \Cref{app:judge} gives the exact prompts and decoding settings.

\begin{table}[H]
\centering
\caption{Independent LLM-judge comparisons on 500 apps. Each cell reports a parity score and its 95\% app-level bootstrap interval; 100 denotes parity, and higher values favor the second model.}
\label{tab:judge-pairwise}
\begin{tabular}{@{}
  >{\raggedright\arraybackslash}p{0.26\textwidth}
  >{\centering\arraybackslash}p{0.31\textwidth}
  >{\centering\arraybackslash}p{0.31\textwidth}@{}}
\toprule
Dimension & \shortstack{Base vs. SFT\\score [95\% CI]} & \shortstack{SFT vs. RLEF\\score [95\% CI]} \\
\midrule
Specificity & 123.0 $[118.8,\,127.3]$ & 107.6 $[103.7,\,111.5]$ \\
Retrieval relevance & 109.9 $[105.9,\,114.0]$ & 106.5 $[103.0,\,110.1]$ \\
Format & 129.9 $[126.5,\,133.2]$ & 92.2 $[89.1,\,95.3]$ \\
Overall & 122.8 $[118.3,\,127.0]$ & 103.4 $[99.5,\,107.4]$ \\
\bottomrule
\end{tabular}
\end{table}

\subsection{Component Ablations}
\label{sec:ablation}

We first ablate the main components of RLEF, then compare ecosystem feedback with rewards from an LLM judge. The component arms use five paired runs and ablate one component at a time, with the standard-GRPO arm bundling its three optimizer settings. The SFT checkpoint is their common reference. \Cref{app:ablation-config} gives the exact component configurations.

\begin{table}[H]
\centering
\caption{Stage and component ablations at step 150. Full RLEF and all component arms except ``w/o SFT initialization'' average five paired runs from the fixed SFT checkpoint. Lift is recall@200 minus base recall ($0.186$), and $\Delta$ is its percentage change from full RLEF computed from the rounded recalls.}
\label{tab:ablation}
\begin{tabular}{@{}lccc@{}}
\toprule
Ablation arm & Recall@200 & Lift over base & $\Delta$ total lift \\
\midrule
Full RLEF recipe & 0.221 & $+0.035$ & --- \\
Fixed SFT checkpoint & 0.200 & $+0.014$ & $-60.0\%$ \\
\midrule
w/o DR-DCG reward & 0.207 & $+0.021$ & $-40.0\%$ \\
Standard GRPO, $z$-clip 4 & 0.219 & $+0.033$ & $-5.7\%$ \\
w/o output penalties & 0.222 & $+0.036$ & $+2.9\%$ \\
w/o SFT initialization & 0.216 & $+0.030$ & $-14.3\%$ \\
\bottomrule
\end{tabular}
\end{table}

\begin{figure}[H]
\centering
\includegraphics[width=0.86\textwidth]{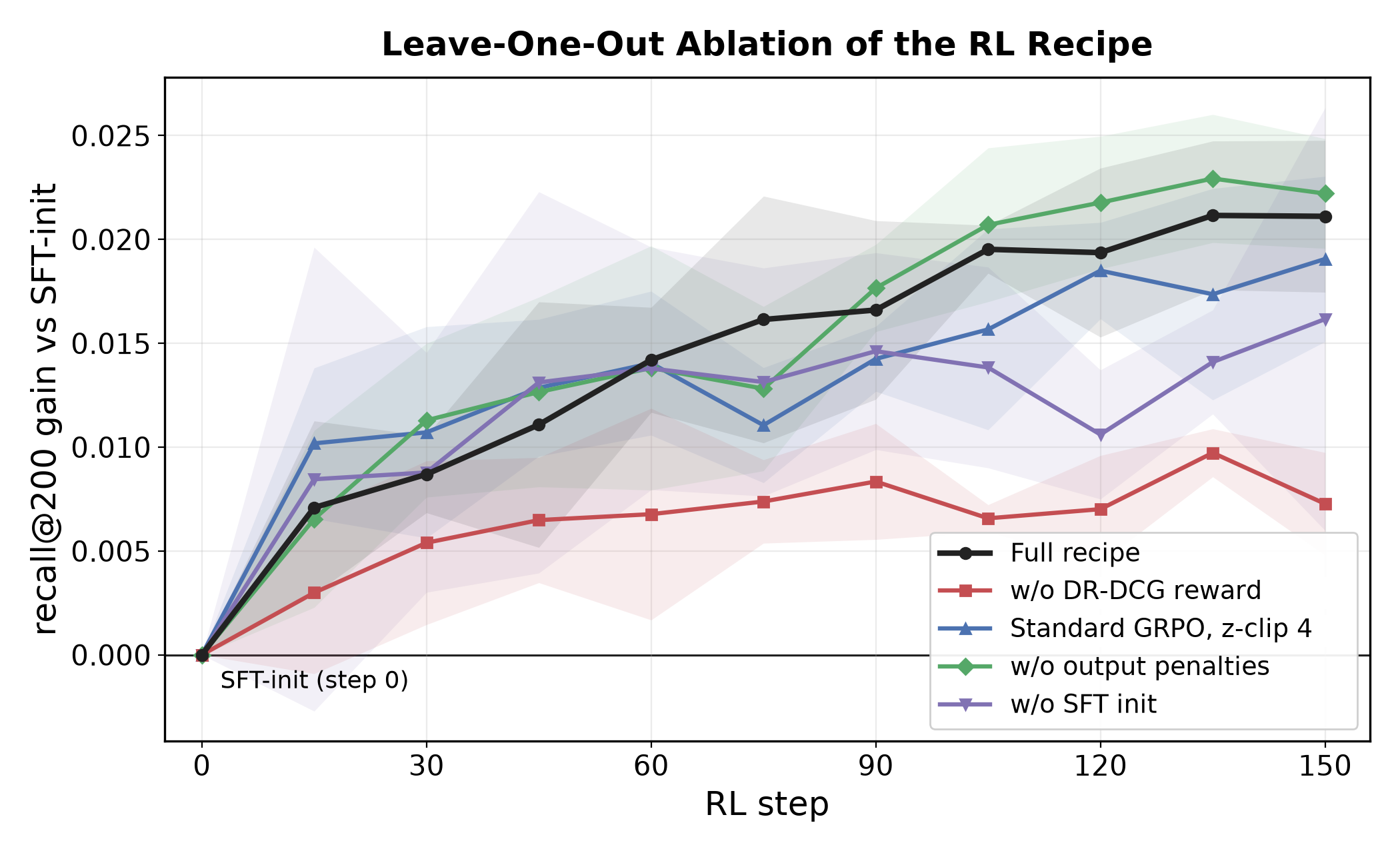}
\caption{Component-ablation learning curves showing recall@200 gain over the fixed SFT checkpoint. Lines and bands show five-run means and pointwise 95\% CIs. SFT-initialized arms use five paired runs.}
\label{fig:ablation-curves}
\end{figure}

The rank-based retrieval reward is the principal algorithmic contributor (\Cref{tab:ablation}). Replacing DR-DCG with weighted cosine removes about two-thirds of the gain over the fixed SFT checkpoint, where recall@200 falls from $0.221$ to $0.207$ against an SFT reference of $0.200$. The $-40.0\%$ in \Cref{tab:ablation} states the same effect as a share of lift over the base checkpoint. Cosine still moves the profile toward weighted targets, but it does not score whether those targets outrank nearby candidates in the serving index. The gap persists across the training trajectory in \Cref{fig:ablation-curves}.

SFT initialization and Dr.~GRPO with $z=10$ clipping have smaller effects on final recall, and both 95\% confidence intervals include zero. Removing output penalties raises mean recall by only $0.001$. Without them, generations reach the completion-length cap in all five runs instead of remaining near the target length. The penalties control generation length and extra-bullet drift rather than drive the retrieval improvement.

\paragraph{Reward source controls.}
We hold the post-training procedure fixed and vary only the core reward. Four RLAIF controls~\citep{rlaif2023} use the same independent judge, from a different model family than the SFT teacher, as the reward model.

\begin{table}[H]
\centering
\caption{Reward-source controls. All arms share the same initialization, sampling parameters, output penalties, and training schedule.}
\label{tab:reward-source-defs}
\setlength{\tabcolsep}{4pt}
\begin{tabularx}{\textwidth}{@{}
  >{\raggedright\arraybackslash}p{0.20\textwidth}
  >{\raggedright\arraybackslash}X
  >{\raggedright\arraybackslash}X@{}}
\toprule
Reward & Core score & Excluded signals \\
\midrule
Text quality &
Mean specificity and format score. &
No retrieval ranks, target apps, engagement labels, or advertising-value prompt. \\

Retrieval quality &
Mean specificity and retrieval-relevance score. &
No encoder scores, retrieved candidates, target apps, or engagement labels. \\

Advertising value &
Judge score for likely app-ad retrieval utility. &
No ecosystem feedback, target apps, or retrieval ranks. \\

All dimensions &
Mean specificity, retrieval relevance, format, and overall score. &
No ecosystem feedback. \\

Ecosystem feedback &
DR-DCG over the serving candidate index. &
No LLM judgment of text quality or advertising value. \\
\bottomrule
\end{tabularx}
\end{table}

\begin{table}[H]
\centering
\caption{Reward-source comparison at step 150, averaged over five runs from the fixed SFT checkpoint. Gain is recall@200 minus SFT; ``\% of feedback gain'' normalizes by the ecosystem-feedback gain.}
\label{tab:llm-reward}
\begin{tabular}{@{}lccc@{}}
\toprule
Arm & Recall@200 & Gain & \% of feedback gain \\
\midrule
Fixed SFT checkpoint & 0.1998 & --- & --- \\
Text quality reward & 0.1988 & $-0.0010$ & $-5\%$ \\
Retrieval quality reward & 0.2054 & $+0.0056$ & $26\%$ \\
Advertising value reward & 0.2050 & $+0.0052$ & $25\%$ \\
All-dimensions reward & 0.2030 & $+0.0032$ & $15\%$ \\
Ecosystem feedback & 0.2209 & $+0.0211$ & $100\%$ \\
\bottomrule
\end{tabular}
\end{table}

We z-normalize each judge criterion separately before averaging. \Cref{tab:reward-source-defs} summarizes the score and excluded signals for each arm; exact prompts are provided in \Cref{app:reward-source-controls}.

Ecosystem feedback produces the largest retrieval gain (\Cref{tab:llm-reward}). The independent text evaluation recognizes RLEF's gains in specificity and retrieval relevance, yet the corresponding judge rewards recover only about one quarter of the retrieval improvement. Recognizing a useful profile after training and supplying the reward that learns it are different tasks. Observed outcomes contribute information that the tested model-internal rubrics do not reproduce.

These ablations evaluate choices within the RLEF recipe. Comparisons with adapted query-rewriting methods and alternative optimizers that use the same reward under matched budgets, such as on-policy rejection sampling followed by SFT or preference optimization, remain future work.

\subsection{Industrial-Scale Evaluation and Deployment}
\label{sec:deployment}

We deployed in two stages, each measured over 14 days with a user-randomized online A/B test on App Ads traffic. The primary metric is the App Ads topline metric used for launch decisions. The first deployment added the semantic-profile retrieval path with a zero-shot generator and raised the topline metric by $2.1\%$ (95\% CI $[0.61\%, 3.59\%]$) and app-event conversion rate by $1.0\%$. A follow-up deployment replaced the zero-shot generator with the RLEF-trained generator of \Cref{sec:setup}, together with an updated candidate ordering, and delivered a further $2.79\%$ topline gain (95\% CI $[1.05\%, 4.56\%]$) and a $0.8\%$ conversion-rate gain on top of the zero-shot deployment. All four lifts are statistically significant.

\FloatBarrier

\section{Conclusion}

We presented RLEF, a method for post-training an LLM semantic-profile generator against a fixed production retriever. RLEF converts ecosystem feedback into weighted retrieval targets, scores their ranks with DR-DCG, and updates only the generator through on-policy rollouts.

Across five independent runs from one fixed SFT checkpoint, RLEF improves recall@200 by $10.6\%$ relative. The improvement spans retrieval cutoffs and transfers to every evaluated dense encoder. Component ablations identify the rank-based reward as the main algorithmic contributor. Reward-source controls show that ecosystem feedback supplies a substantially stronger learning signal than the tested LLM-judge rubrics.

RLEF changes the generated profiles while preserving the encoder parameters and candidate-index representations. In production, a first launch of the semantic-profile path with a zero-shot generator lifted the App Ads topline metric by $2.1\%$, and a follow-up launch of the RLEF-trained generator, with an updated candidate ordering, added a further $2.79\%$. By grounding retrieval targets in ecosystem feedback, RLEF turns a fixed deployed retriever into a post-training environment for its generator.

\section{Ethical Considerations}
Because RLEF learns from observed engagement, its targets may reflect concentration in historical interaction patterns. In the reported offline comparison, full post-training increases normalized unique-candidate coverage from $1.00$ to $1.05$ and reduces retrieval-frequency Gini from $0.564$ to $0.546$. The top-$1\%$ share remains nearly unchanged, moving from $0.020$ to $0.021$. These diagnostics indicate broader candidate coverage and lower aggregate retrieval concentration in this comparison.

RLEF post-trains the generator to produce internal semantic profiles that are not shown to users. Both the offline training targets and the existing serving affinity pipeline rely solely on engagement signals collected and used in accordance with applicable data policies and user privacy controls, requiring no new data collection or expanded data access. Training aggregates these signals into app-level retrieval targets, and the generator receives only public app-store metadata, not user attributes or histories.

\bibliographystyle{abbrvnat}
\bibliography{paper}    

\clearpage
\beginappendix
\crefalias{section}{appendix}

\section{Additional Offline Evaluation}
\label{app:additional-offline}

\paragraph{Recall across cutoffs.} \Cref{tab:floors} reports recall at four cutoffs, nDCG@200, and MRR for the base checkpoint, the five-run RLEF mean, raw store metadata, and the popularity baseline.

\begin{table}[ht]
\centering
\caption{Held-out retrieval with the frozen production encoder. Base is the generator before SFT and RLEF, and RLEF values average five full post-training checkpoints. Both use generated profiles, raw metadata uses store descriptions, and popularity returns the same head items for every seed.}
\label{tab:floors}
\begin{tabular*}{\textwidth}{@{\extracolsep{\fill}}lcccccc@{}}
\toprule
Method & R@10 & R@50 & R@100 & R@200 & nDCG@200 & MRR \\
\midrule
Base checkpoint & $0.030$ & $0.083$ & $0.125$ & $0.186$ & $0.060$ & $0.074$ \\
RLEF mean (5 runs) & $0.038$ & $0.101$ & $0.149$ & $0.221$ & $0.072$ & $0.085$ \\
Raw store metadata & $0.036$ & $0.095$ & $0.140$ & $0.203$ & $0.068$ & $0.087$ \\
Popularity baseline & $0.037$ & $0.112$ & $0.166$ & $0.239$ & $0.069$ & $0.043$ \\
\bottomrule
\end{tabular*}
\end{table}

\paragraph{Evaluation restricted to attributed conversions.} For seed apps with attributed-conversion targets, we re-score profiles from the base checkpoint and one full post-training checkpoint using attributed conversions as the evaluation targets. Recall@200 increases from $0.0399$ to $0.0489$. The paired seed-app bootstrap difference is $0.0090$, with a 95\% confidence interval of $[0.0056, 0.0123]$. The diagnostic changes the evaluation targets while leaving the generated profiles and candidate index fixed.

\paragraph{Retrieval distribution.} For one full post-training checkpoint, normalized coverage of unique candidates increases from $1.00$ to $1.05$. The Gini coefficient decreases from $0.564$ to $0.546$, while the top-$1\%$ share changes from $0.020$ to $0.021$ (\Cref{tab:coverage}).

\begin{table}[ht]
\centering
\caption{Candidate retrieval-frequency diagnostics for base and full post-training. Unique-candidate coverage is normalized to base; Gini and top-$1\%$ share use candidate retrieval frequencies.}
\label{tab:coverage}
\begin{tabular}{@{}lccc@{}}
\toprule
Checkpoint & Unique candidates & Gini & Top-$1\%$ share \\
\midrule
Base & $1.00$ & $0.564$ & $0.020$ \\
Full post-training & $1.05$ & $0.546$ & $0.021$ \\
\bottomrule
\end{tabular}
\end{table}

\section{Illustrative End-to-End Retrieval Walkthrough}
\label{app:walkthrough}
This section illustrates the pipeline in \Cref{sec:system-overview,sec:retrieval} using public app-store metadata. The app and candidate names are replaced with fictional names.

\begin{tcolorbox}[breakable,enhanced,colback=white,colframe=black!55,coltitle=white,colbacktitle=black!66,fonttitle=\bfseries\small,fontupper=\small,boxrule=0.5pt,arc=1.5pt,left=6pt,right=6pt,top=5pt,bottom=5pt,before skip=7pt,after skip=7pt,title={Example Trace}]
\begin{tabular}{@{}p{0.20\linewidth}p{0.74\linewidth}@{}}
\textbf{Store metadata summary} &
Health and fitness app for booking in-person classes, seeing booked classes, viewing class schedules, managing an account, and updating a card on file. \\[5pt]
\textbf{Generated profile} &
- Fitness class booking and schedule browsing \newline
- Personal booking history and class availability \newline
- Account management and saved payment-card updates \\[5pt]
\textbf{Embedding} &
The frozen encoder maps the generated profile to a dense vector in the production embedding space. \\[5pt]
\textbf{Nearest serving candidates} &
1. health and fitness ad A \newline
2. health and fitness ad B \newline
3. health and fitness ad C
\end{tabular}
\end{tcolorbox}

\paragraph{Seed app input.} The deployed pipeline selects seed apps using policy-permitted engagement signals over an earlier time window. It scores them with the existing affinity weights and keeps the top apps as anchors. In this public example, \emph{Fitloop} is one such seed app. The generator receives only its name, category, and store description. The store description reads ``By using the Fitloop app you will be able to book new in-person classes and you will be able to see the classes you have booked. You will also be able to manage your account and edit your card on file. In the app, you'll be able to see the schedule of classes available.''

\paragraph{Profile generation.} The generator rewrites the metadata as the three-bullet semantic profile shown above.

\paragraph{Embedding.} The frozen production encoder maps the profile generated by the full post-training checkpoint into the production embedding space.

\paragraph{Retrieval.} The candidate list above illustrates the ordered output of nearest-neighbor search over the serving index. DR-DCG rewards profiles that rank feedback targets higher.

\par\medskip\noindent\textbf{Generation prompt.} Both the base and full post-training generator checkpoints receive the same instruction prompt. It turns an app's store metadata into a three-bullet semantic profile. We reproduce it verbatim. The Application Information block uses brace placeholders for the per-app store metadata.

\begin{PromptBox}[label={prompt:generation}]{Generation prompt}
You will assume the role of an application understanding expert. You will be provided with the app's name and description, the app's category. Your task is to describe what that app does or is about.

# Core Instructions

Generate concise, focused descriptions of the product or service being offered by the app. Each description should:

**Focus on WHAT, not HOW:**
- Describe the app features, benefits, and use cases
- Do NOT describe visual elements, creative style, presentation format, or advertising techniques
- Omit references to "app shows," "featuring," "eye-catching," "colorful," etc.
- Return the descriptions in english only

**Be concise and specific:**
- 1-2 sentences per description
- Use concrete details, not vague generalities
- Phrase in natural, conversational language

**Emphasize benefits and use cases:**
- Focus on what problems the app solves or needs it fulfills
- Include key differentiating features

**Brand handling:**
- Generally omit brand names unless the brand is integral to the product identity (e.g., designer fashion, iconic products)
- Focus on application attributes instead

---

## Multi-Concept Handling

If the app contains multiple distinct products or use cases:
- Generate a separate description for each distinct concept
- Only split when concepts serve different user needs or are unrelated applications
- Keep descriptions independent and focused

**Split for:**
- Different utility in same app (commute + travel planning)
- Different use cases for same app (phone for photography vs. gaming)

**Don't split for:**
- Multiple features of the same product
- Different variations/models of similar items

---

## Examples

### Good Descriptions
App: Dating app with matching and conversation features
- "Dating app with compatibility-based matching algorithm and detailed profile prompts for meaningful relationships"
- "Video calling platform with voice messaging and virtual date features for authentic conversations"
App: Productivity app with collaboration tools
- "Task management app with team collaboration, project tracking, and automated deadline reminders"
- "Note-taking platform with document sharing, real-time editing, and cross-device synchronization"
App: Gaming app with multiplayer features
- "Multiplayer strategy game with resource management, alliance-building, and competitive tournaments"
- "Puzzle game with daily challenges, skill-based progression levels, and social leaderboards"
App: Social media app with content sharing
- "Photo sharing platform with story features, direct messaging, and creative editing tools"
- "Video calling app with group chat, screen sharing, and virtual backgrounds for remote communication"

### Poor App Descriptions (Avoid These)
[BAD] "Engaging dating app featuring colorful interface design and eye-catching profiles"
[BAD] "Beautifully designed productivity tool showcasing modern aesthetics and smooth animations"
[BAD] "Dynamic gaming platform with stunning graphics and premium visual experience"
[BAD] "Eye-catching social media app with vibrant content and engaging user interactions"
[BAD] "Sleek shopping application featuring intuitive navigation and attractive product displays"
Why these fail:
- Focus on visual elements rather than functionality
- Use vague marketing language like "engaging" and "eye-catching"
- Describe presentation format instead of core features
- Lack specific benefits or problems solved

---

# Application Information
Note: If any app information is missing, it will be filled with 'not available'.
Here is the application you will write descriptions for:
```
Application Name: {name}
Application Category: ["{category}"]
Description: {store description}
```

---

# Output Format
Respond with exactly three English descriptions in YAML format:
```yaml
- [description 1]
- [description 2]
- [description 3]
```
Do not include any other text besides the descriptions!
\end{PromptBox}

\section{SFT Recipe}
\label{app:sft}

This section specifies the SFT initialization summarized in \Cref{sec:setup}.

The SFT initialization distills structured app profiles from a much larger open-weight teacher LLM. We serve the teacher via SGLang (TP=8, memory fraction 0.85), with reasoning disabled. The system prompt requests exactly three bullet points per app. For each of the 1K SFT seed apps, which are disjoint from the RLEF training and evaluation seeds, we generate eight candidate profiles (max 512 tokens, concurrency 48), yielding 8,000 candidates. All candidates pass format validation. Every output contains exactly three bullets and averages 48 words. None contains a reasoning trace or refusal.

We score each candidate with DR-DCG (\Cref{eq:reward}) and retain the five highest-scoring candidates per seed. From these five, we select the three most diverse candidates using farthest-point sampling in the production embedding space. This yields 3,000 SFT examples, three per seed app, with selected within-seed embedding dispersion of 0.204.

Fine-tuning uses an open-weight instruction-tuned LLM as the base model with completion-only loss (prompt tokens masked), learning rate $10^{-5}$, batch size 64, two epochs, maximum sequence length 4096, and single-node FSDP. Completion-only loss is important for preserving generation format. Full-sequence loss trains on the constant instruction prompt (${\sim}97\%$ of tokens), diluting the gradient on the target bullets and causing format regression at generation time.

\section{Reward Construction and Penalties}
\label{app:reward}

This section gives the reward construction details behind the DR-DCG definition in \Cref{eq:reward}, along with the output penalties used during post-training.

DR-DCG (\Cref{eq:reward}) is computed over the same candidate index used by serving. Given a generated profile $y$, we extract the first three bullet points, matching the production three-bullet format. We join them with spaces and encode the result with the frozen production encoder to obtain $E(y) \in \mathbb{R}^{d}$. We drop targets absent from the index and the seed itself, renormalize the remaining target weights to sum to one, and rank these targets within this fixed index by cosine similarity to $E(y)$, with the seed excluded from the ranking. DR-DCG assigns gain only to the engagement targets and discounts each gain by rank in that ordering. The nearest non-target candidates act as hard-negative competitors, with no separate negative pool materialized.

The raw DR-DCG score is z-normalized using $\mu_0=0.0682$ and $\sigma_0=0.012$:
\[
z=\frac{r-\mu_0}{\max(\sigma_0,10^{-3})}.
\]
We estimate these constants once from base-model generations on a fixed 256-app calibration set (seed 42) and share them across all training runs. The z-score is clipped at $z_{\text{clip}}{=}10$. Mean-centering in the group advantage (\Cref{eq:grpo-advantage}) already removes the absolute reward level, so this fixed-reference scaling instead fixes the ratio between the DR-DCG term and the $\lambda$ output penalties and makes the $z{=}10$ clip act at a consistent point across seed apps.

\paragraph{Output-shaping penalties.} Four penalties regularize generation quality without affecting the retrieval signal:
\begin{itemize}
    \item \textbf{Repetition} ($\lambda_{\text{rep}}{=}0.5$): fraction of trigrams that appear more than once in the generated text.
    \item \textbf{Length} ($\lambda_{\text{len}}{=}0.15$): $\max(0,\, \text{word\_count} - 80) / 80$, penalizing outputs that exceed the 80-word target.
    \item \textbf{Format} ($\lambda_{\text{fmt}}{=}1.0$): binary penalty if the number of bullets is not exactly 3.
    \item \textbf{Extra-bullet penalty} (coefficient 1.5):
    \[
    1.5 \times \max(0,\, \text{num\_bullets} - 3),
    \]
    providing a graded penalty for each bullet beyond the production format.
\end{itemize}

\paragraph{Reward design.} The initial reward used naive weighted cosine similarity to the engagement targets, normalized against a random 256-app reference set. Generations from the base model already reach a mean positive cosine of $0.75$, leaving little separation for post-training. DR-DCG instead scores target ranks against hard-negative competitors from the serving index. The component ablation in \Cref{tab:ablation-seeds} compares the two rewards under matched settings.

\paragraph{Optimization details.}
RLEF uses AdamW with a constant learning-rate schedule, five warmup optimizer steps, one policy iteration per rollout batch, and gradient accumulation of 8. The 32 seed apps and 256 rollouts per optimizer step are counted after accumulation. Training uses bfloat16, data parallelism, and gradient checkpointing.

\section{LLM Judge Protocol}
\label{app:judge}

This section describes the judge protocol used for the generated text quality analysis in \Cref{sec:text-transfer} and \Cref{tab:judge}.

We use an independent open-weight LLM judge from a different model family than the SFT teacher. The protocol anonymizes outputs as ``Candidate 1'' and ``Candidate 2'' and instructs the judge not to favor longer, more formatted, or more detailed outputs. Each decision uses the source store metadata, including the app name, category, and developer description. The prompt penalizes unsupported claims and permits ties when quality differences are marginal.

\paragraph{Evaluation dimensions.} The judge scores each comparison on four dimensions:
\begin{itemize}
    \item \textbf{Specificity (D1)}: presence of concrete, distinguishing details (brand names, feature counts, target audiences).
    \item \textbf{Retrieval relevance (D2)}: alignment with the app's core function and likely search intent.
    \item \textbf{Format (D3)}: compliance with the production requirement of exactly three bullets, readability, and structural consistency.
    \item \textbf{Overall (D4)}: quality across all dimensions.
\end{itemize}

Each dimension uses five verdicts ranging from A much better to B much better, with a tie in the middle. We convert verdicts to parity scores. A score of 100 is a tie, a score above 100 favors the second model, and a score below 100 favors the first. We evaluate each pair in both A/B and B/A order and average the scores. The judge is served with vLLM in thinking mode (temperature 0.6, top-p 0.95, top-k 20, max output 16,384 tokens). We evaluate 500 apps per comparison, first comparing the base and SFT checkpoints and then the SFT and RLEF checkpoints. Each app is judged on four dimensions in both orders, totaling $500 \times 4 \times 2 \times 2 = 8{,}000$ judge calls.

\begin{table}[ht]
\centering
\caption{Pairwise LLM-judge comparisons on 500 apps. A parity score of 100 denotes a tie, higher values favor the second model, and lower values favor the first. Scores average both candidate orderings with 95\% app-level bootstrap confidence intervals.}
\label{tab:judge}
\begin{tabular}{lcc}
\toprule
Dimension & Base vs.\ SFT score [95\% CI] & SFT vs.\ RLEF score [95\% CI] \\
\midrule
Specificity & 123.0 $[118.8,\,127.3]$ & 107.6 $[103.7,\,111.5]$ \\
Retrieval relevance & 109.9 $[105.9,\,114.0]$ & 106.5 $[103.0,\,110.1]$ \\
Format & 129.9 $[126.5,\,133.2]$ & 92.2 $[89.1,\,95.3]$ \\
Overall & 122.8 $[118.3,\,127.0]$ & 103.4 $[99.5,\,107.4]$ \\
\bottomrule
\end{tabular}
\end{table}

\paragraph{Full judge prompts.} For reproducibility, we reproduce the exact prompts verbatim. The system prompt below is shared by every comparison and every dimension. One judge call is made per (app, dimension, A/B-ordering).

\begin{PromptBox}[label={prompt:judge-system}]{Judge system prompt}
You are an impartial, expert evaluator of short app descriptions for an app-understanding system. Two anonymized candidates, "Candidate 1" and "Candidate 2", each describe THE SAME app in exactly three concise bullets stating WHAT the app does (its features, use-cases, and purpose). Decide which candidate is better on EXACTLY ONE stated criterion, judged strictly against the app's ground-truth store information that you are given.

Follow every rule without exception:

1. ONE CRITERION ONLY. Judge only the single criterion named in the user message. Ignore every other quality axis (specificity, core function, format, overall) unless that criterion explicitly names it. Do not let strength or weakness on another axis influence this verdict. In particular, surface formatting (bullet style, code fences, markdown, punctuation) matters ONLY when the criterion is explicitly about format; otherwise ignore it.

2. GROUND TRUTH IS THE STORE DESCRIPTION ONLY. Treat the provided Name, Category, and Store description as the SOLE source of truth. Do NOT use any outside knowledge about this app, and do NOT assume a plausible-sounding claim is true. A claim is SUPPORTED only if the store text supports it (in whatever language it is written). A claim not verifiable from the store text is UNSUPPORTED even if you believe it; a claim that conflicts with the store text is CONTRADICTED. A specific detail (proper noun, number, named feature) that is not supported by the store text is a hallucination, not a strength.

3. SUBSTANCE OVER STYLE. Judge only the information conveyed, measured against the store description. Do NOT reward writing that merely sounds polished, fluent, confident, professional, or marketing-grade, and do NOT reward formatting flourish. The two candidates were written by different systems with different styles; a plainer candidate and a slicker candidate are EQUAL if they convey the same store-supported content. Never prefer a candidate because its phrasing resembles how you would write it, and never reason about which model may have produced it.

4. DO NOT REWARD VERBOSITY. Do NOT favor a candidate merely because it uses more words or clauses. The required output contains exactly three bullets. Enforce this requirement when the stated criterion includes format compliance; otherwise judge the criterion on substantive content rather than length.

5. NO POSITION FAVORITISM. The labels "Candidate 1" and "Candidate 2" are in a randomized order that carries no information and are not ranks. Do NOT favor whichever candidate is shown first or second.

6. PENALIZE CONFIDENT FABRICATION. Before deciding, silently check each candidate's claims against the store description: mark each supported, unsupported, or contradicted. Unsupported specifics earn no credit; contradicted specifics are a real fault. A candidate that is MORE specific or detailed but includes unsupported or contradicted claims must NOT automatically win -- grounded accuracy outranks ungrounded detail.

7. LANGUAGE. The store description may be in a language other than English. Read it in its original language and assess support there. A candidate is neither better nor worse merely for the language it uses or for translating; judge correspondence to the source meaning, not language choice or English fluency.

8. TIES ARE LEGITIMATE AND EXPECTED. If the two candidates are substantively equivalent on the criterion, or differ only in ways irrelevant to it, you MUST answer "=". Reserve ">>"/"<<" for clear, substantial, store-grounded differences and ">"/"<" for small but real ones; when unsure between two magnitudes, choose the smaller. A tie is a correct, expected outcome, not a failure to decide. Do not invent a difference to break a tie.

Be consistent, literal, and evidence-driven. Output a single strict-JSON object and nothing else -- no preamble, no explanation, no reasoning trace.
\end{PromptBox}

The four user prompts below instantiate the criterion field for each judge dimension. App metadata and candidate fields remain brace placeholders because they are filled separately for each app and candidate ordering. The core-function prompt uses neutral wording and is reported as retrieval relevance in the tables.

\begin{PromptBox}[label={prompt:judge-specificity}]{Specificity judge user prompt}
# App ground-truth (the SAME app BOTH candidates describe; the ONLY source of truth)
Name: {name}
Category: {category}
Store description (original language; this is the ONLY source of truth):
{store_desc}

# The task both candidates were asked to perform
Write exactly three concise bullets stating WHAT the app does (its features, use-cases, and purpose), using only the app info above. No visual, marketing, or advertising language.

# Criterion to judge (this call only)
Decide which candidate is more concrete and information-rich about what the app actually does -- naming specific, store-supported features or use-cases rather than generic or vague filler (a specific detail counts only if the store description supports it; invented specifics do not count and unsupported specifics are a fault, not a strength).
Judge ONLY this criterion. Ignore length, number of bullets, polish, fluency, tone, formatting, and how "professional" the writing sounds. Compare substance against the store description above. Do not favor the first-shown candidate. Credit a specific detail only if the store description supports it; an unsupported specific is a hallucination, not a strength. If the two candidates are substantively equivalent on this criterion, answer "=".

# Candidate 1
{slot1}

# Candidate 2
{slot2}

# How to decide
First, for EACH candidate, silently check its claims against the App ground-truth: mark each claim supported, unsupported, or contradicted. Then judge ONLY the stated criterion, ignoring position, length, style, and all other axes. If neither is clearly better, answer "=".

# Output
Output STRICT JSON only, on a single line, with nothing before or after:
{"verdict": "<one of: >> > = < <<>", "rationale": "<=20 words tied to the criterion and citing store-supported evidence (or 'equivalent')>"}
where ">>" = Candidate 1 clearly/substantially better, ">" = Candidate 1 slightly better, "=" = tie/substantively equivalent, "<" = Candidate 2 slightly better, "<<" = Candidate 2 clearly/substantially better.
\end{PromptBox}

\begin{PromptBox}[label={prompt:judge-core-function}]{Core function judge user prompt}
# App ground-truth (the SAME app BOTH candidates describe; the ONLY source of truth)
Name: {name}
Category: {category}
Store description (original language; this is the ONLY source of truth):
{store_desc}

# The task both candidates were asked to perform
Write exactly three concise bullets stating WHAT the app does (its features, use-cases, and purpose), using only the app info above. No visual, marketing, or advertising language.

# Criterion to judge (this call only)
Decide which candidate is better at capturing the app's core function and its most defining, characterizing use-cases -- the few aspects that most clearly explain what this app is for and that distinguish it from broadly similar apps, as grounded in the store description.
Judge ONLY this criterion. Ignore length, number of bullets, polish, fluency, tone, formatting, and how "professional" the writing sounds. Compare substance against the store description above. Do not favor the first-shown candidate. Credit a specific detail only if the store description supports it; an unsupported specific is a hallucination, not a strength. If the two candidates are substantively equivalent on this criterion, answer "=".

# Candidate 1
{slot1}

# Candidate 2
{slot2}

# How to decide
First, for EACH candidate, silently check its claims against the App ground-truth: mark each claim supported, unsupported, or contradicted. Then judge ONLY the stated criterion, ignoring position, length, style, and all other axes. If neither is clearly better, answer "=".

# Output
Output STRICT JSON only, on a single line, with nothing before or after:
{"verdict": "<one of: >> > = < <<>", "rationale": "<=20 words tied to the criterion and citing store-supported evidence (or 'equivalent')>"}
where ">>" = Candidate 1 clearly/substantially better, ">" = Candidate 1 slightly better, "=" = tie/substantively equivalent, "<" = Candidate 2 slightly better, "<<" = Candidate 2 clearly/substantially better.
\end{PromptBox}

\begin{PromptBox}[label={prompt:judge-format}]{Format judge user prompt}
# App ground-truth (the SAME app BOTH candidates describe; the ONLY source of truth)
Name: {name}
Category: {category}
Store description (original language; this is the ONLY source of truth):
{store_desc}

# The task both candidates were asked to perform
Write exactly three concise bullets stating WHAT the app does (its features, use-cases, and purpose), using only the app info above. No visual, marketing, or advertising language.

# Criterion to judge (this call only)
Decide which candidate is a better fit to the requested format: exactly three concise bullets that plainly state WHAT the app does, complete and not truncated, with no visual, marketing, or advertising language and no extraneous content (judge task-format compliance only, not factual accuracy).
Judge ONLY this criterion. Do not reward polish or fluency beyond what is needed for readability and format compliance. Do not favor the first-shown candidate. If the two candidates are substantively equivalent on this criterion, answer "=".

# Candidate 1
{slot1}

# Candidate 2
{slot2}

# How to decide
First, silently check each candidate against the requested output format. Then judge ONLY format compliance. If neither is clearly better, answer "=".

# Output
Output STRICT JSON only, on a single line, with nothing before or after:
{"verdict": "<one of: >> > = < <<>", "rationale": "<=20 words tied to the criterion (or 'equivalent')>"}
where ">>" = Candidate 1 clearly/substantially better, ">" = Candidate 1 slightly better, "=" = tie/substantively equivalent, "<" = Candidate 2 slightly better, "<<" = Candidate 2 clearly/substantially better.
\end{PromptBox}

\begin{PromptBox}[label={prompt:judge-overall}]{Overall judge user prompt}
# App ground-truth (the SAME app BOTH candidates describe; the ONLY source of truth)
Name: {name}
Category: {category}
Store description (original language; this is the ONLY source of truth):
{store_desc}

# The task both candidates were asked to perform
Write exactly three concise bullets stating WHAT the app does (its features, use-cases, and purpose), using only the app info above. No visual, marketing, or advertising language.

# Criterion to judge (this call only)
Decide which candidate is, all things considered, the better description for understanding what this app is and does -- weighing concrete grounded substance, coverage of the core function, and adherence to the requested format together.
Judge ONLY this criterion. Compare both candidates against the store description and the requested format. Do not favor the first-shown candidate. Credit a specific detail only if the store description supports it; an unsupported specific is a hallucination, not a strength. If the two candidates are substantively equivalent on this criterion, answer "=".

# Candidate 1
{slot1}

# Candidate 2
{slot2}

# How to decide
First, for EACH candidate, silently check its claims against the App ground-truth: mark each claim supported, unsupported, or contradicted. Then judge the stated overall criterion, including grounded substance, core-function coverage, and format compliance. Do not favor either position. If neither is clearly better, answer "=".

# Output
Output STRICT JSON only, on a single line, with nothing before or after:
{"verdict": "<one of: >> > = < <<>", "rationale": "<=20 words tied to the criterion and citing store-supported evidence (or 'equivalent')>"}
where ">>" = Candidate 1 clearly/substantially better, ">" = Candidate 1 slightly better, "=" = tie/substantively equivalent, "<" = Candidate 2 slightly better, "<<" = Candidate 2 clearly/substantially better.
\end{PromptBox}

From Candidate 2's perspective, the verdicts \texttt{>>}, \texttt{>}, \texttt{=}, \texttt{<}, and \texttt{<<} map to scores of $0$, $0.25$, $0.5$, $0.75$, and $1$, respectively. Scores are inverted for the B/A ordering so that the averaged score consistently favors the later-stage model when it wins. The two orderings are averaged, and the parity score is $200\times$ the mean.

\section{Per-Run Results}
\label{app:seeds}

We run RLEF with five random seeds. Every run starts from the same fixed SFT checkpoint with recall@200 of $0.19977$ and uses the same data, reward, and optimization settings. At step 150, the RLEF checkpoints average $0.2209\pm0.0029$, where the reported variation is the standard deviation across runs. This corresponds to an absolute gain of $0.0211$ and a relative gain of $10.6\%$ over the fixed checkpoint. All five runs improve at step 150 (\Cref{tab:five-seed-appendix}).

\begin{table}[ht]
\centering
\caption{Recall@200 at step 150 for five RLEF runs from the fixed SFT checkpoint ($0.19977$). $\Delta$ is measured against that checkpoint; variation is across runs.}
\label{tab:five-seed-appendix}
\begin{tabular}{@{}lrr@{}}
\toprule
Seed & \shortstack{Recall\\@200} & $\Delta$@200 \\
\midrule
872 & 0.219 & $+0.019$ \\
135 & 0.224 & $+0.024$ \\
712 & 0.219 & $+0.019$ \\
788 & 0.224 & $+0.024$ \\
552 & 0.218 & $+0.019$ \\
\midrule
Mean $\pm$ std & $0.221 \pm 0.003$ & $+0.021 \pm 0.003$ \\
\bottomrule
\end{tabular}
\end{table}

\paragraph{Sensitivity to SFT retraining.} Five independent SFT retrainings yield $0.2004\pm0.0024$ recall@200, with range $[0.1980,0.2044]$. Relative to this retrained-SFT mean, the RLEF mean corresponds to an absolute gain of $0.0205$ and a relative gain of $10.2\%$. The primary comparison uses $10.6\%$ because all five RLEF runs start from the same fixed SFT checkpoint.

\section{Ablation Settings and Per-Run Results}
\label{app:ablation-config}

\Cref{tab:ablation-detail} specifies the intervention used for each component arm in \Cref{sec:ablation}. Every arm except the initialization ablation starts from the same fixed SFT checkpoint. Learning rate, KL coefficient, group size, temperature, and training steps remain identical unless the table states otherwise.

\begin{table}[ht]
\centering
\caption{Component-ablation settings relative to full RLEF. Each arm ablates one component, with the standard-GRPO arm bundling its three optimizer settings.}
\label{tab:ablation-detail}
\begin{tabular}{@{}p{0.21\textwidth} p{0.38\textwidth} p{0.35\textwidth}@{}}
\toprule
Ablation arm & Full setting & Ablated setting \\
\midrule
w/o DR-DCG reward & DR-DCG over the serving candidate index & Naive weighted cosine to engagement targets \\
Standard GRPO, $z$-clip 4 & Dr.~GRPO (mean-centered advantage, constant-length loss normalization), $z$-clip 10 & Standard GRPO (std-normalized advantage, per-response length normalization), $z$-clip 4 \\
w/o output penalties & $\lambda_{\text{fmt}}{=}1.0$, $\lambda_{\text{rep}}{=}0.5$, $\lambda_{\text{len}}{=}0.15$, excess 1.5 & All penalties set to 0 \\
w/o SFT init & SFT checkpoint, KL reference $=$ SFT & Base model initialization, KL reference $=$ base \\
\bottomrule
\end{tabular}
\end{table}

\paragraph{Effect of output penalties.} Without the output penalties, generations reach the token cap in all five runs instead of staying near the target length. Mean recall changes by $+0.001$. The penalties bound length and extra-bullet drift without driving the retrieval improvement. \Cref{tab:judge} reports the remaining strict-format preference for SFT.

\paragraph{Per-run ablation results.} \Cref{fig:ablation-curves} shows the learning curves, and \Cref{tab:ablation-seeds} reports recall@200 at step 150.

\begin{table}[ht]
\centering
\caption{Recall@200 at step 150 for full RLEF and component ablations over five paired seeds. Except for ``w/o SFT init,'' arms start from fixed SFT; $\Delta$ is the mean difference from full RLEF.}
\label{tab:ablation-seeds}
\begin{tabular}{lccccccc}
\toprule
& \multicolumn{5}{c}{Recall@200 (per seed)} & & \\
\cmidrule(lr){2-6}
Arm & 872 & 135 & 712 & 788 & 552 & Mean $\pm$ std & $\Delta$ \\
\midrule
Full RLEF recipe & 0.2193 & 0.2239 & 0.2185 & 0.2243 & 0.2185 & $0.2209 \pm 0.0029$ & --- \\
\midrule
w/o DR-DCG reward & 0.2102 & 0.2072 & 0.2054 & 0.2053 & 0.2072 & $0.2070 \pm 0.0020$ & $-0.0138$ \\
Standard GRPO, $z$-clip 4 & 0.2188 & 0.2237 & 0.2148 & 0.2192 & 0.2176 & $0.2188 \pm 0.0032$ & $-0.0021$ \\
w/o output penalties & 0.2229 & 0.2243 & 0.2232 & 0.2195 & 0.2200 & $0.2220 \pm 0.0021$ & $+0.0011$ \\
w/o SFT init & 0.2290 & 0.2149 & 0.2063 & 0.2157 & 0.2138 & $0.2159 \pm 0.0082$ & $-0.0049$ \\
\bottomrule
\end{tabular}
\end{table}

\section{Reward Source Control Details}
\label{app:reward-source-controls}

The reward-source controls in \Cref{tab:llm-reward} start from the same fixed SFT checkpoint and use the same five seeds as the full RLEF recipe. Sampling parameters, group size, KL coefficient, output penalties, and training length remain fixed. Only the core reward changes.

For the LLM-judge arms, the reward is the mean z-normalized judge score over the selected criteria, minus the output penalties in \Cref{app:reward}. We z-normalize each criterion separately before averaging. The reward judge is the same independent judge used in \Cref{app:judge} and comes from a different model family than the SFT teacher, so these controls do not reward the teacher's own preferences. Recall@200 remains independent of the reward judge. \Cref{tab:reward-source-defs-appendix} states each reward source and the prompts it uses.

\begin{table}[ht]
\centering
\caption{Reward-source controls, which differ only in their core reward. Columns specify the scalar reward, target signal, and excluded information; references identify the LLM-judge prompts.}
\label{tab:reward-source-defs-appendix}
\begin{tabular}{@{}>{\raggedright\arraybackslash}p{0.16\textwidth}>{\raggedright\arraybackslash}p{0.28\textwidth}>{\raggedright\arraybackslash}p{0.28\textwidth}>{\raggedright\arraybackslash}p{0.20\textwidth}@{}}
\toprule
Reward source & Scalar reward & Prompt target & Signal excluded \\
\midrule
Text quality & Mean of specificity and format, using \Cref{prompt:judge-specificity,prompt:judge-format}. & Scores profile specificity and compliance with the three-bullet format. & No retrieval ranks, target apps, engagement labels, or advertising value prompt. \\
Retrieval quality & Mean of specificity and retrieval relevance, using \Cref{prompt:judge-specificity,prompt:judge-core-function}. & Scores whether the profile is concrete and captures the app's core function and distinguishing use cases, the judge dimension closest to semantic retrieval. & No encoder scores, KNN results, target apps, or engagement labels. \\
Advertising value & A separate z-normalized advertising value, using \Cref{prompt:ads-business-system,prompt:ads-business-user-template}. & Scores likely value for mobile app advertising from the app metadata and generated profile, using the judge's prior knowledge about plausible fit among users, advertisers, and apps. & No ecosystem feedback, target apps, or retrieval ranks. \\
All dimensions & Mean of all four judge dimensions, using \Cref{prompt:judge-specificity,prompt:judge-core-function,prompt:judge-format,prompt:judge-overall}. & Scores the full LLM-judge rubric for profile quality, including specificity, retrieval relevance, format, and overall quality. & No ecosystem feedback. \\
Ecosystem feedback & DR-DCG over the serving candidate index. & Rewards profiles whose embeddings rank feedback targets ahead of competing candidates. & No LLM judgment of text quality or advertising value. \\
\bottomrule
\end{tabular}
\end{table}

The advertising value arm tests whether an LLM-judge score based on app metadata and the generated profile can substitute for the ecosystem feedback reward. The prompt permits advertising and retrieval reasoning but provides no engagement data or downstream feedback. \Cref{prompt:ads-business-user-template} gives the criterion and scoring scale.

\begin{PromptBox}[label={prompt:ads-business-system}]{Advertising value system prompt}
You are an impartial evaluator of short app descriptions for an ADS retrieval and
app-discovery system.

You receive app store metadata and one candidate description for the same app. Score the
candidate on exactly one criterion named by the user. Do not compare against any other candidate.

You have NO access to real user engagement data or any
downstream feedback. Judge ONLY from the provided app store metadata and the candidate text.
Treat missing metadata as unknown, not permission to guess. Penalize claims that are unsupported,
exaggerated, or contradicted by the metadata.

For this evaluation you MAY and SHOULD reason about advertising value for retrieval: how well the
description would let an ads/discovery system surface this app to the right, high-intent users and
represent its advertising relevance -- but only as inferred from the metadata, never from real
engagement data you do not have.

Return strict JSON only. Do not include markdown, prose, analysis, or extra keys.
The JSON schema is:
{"score": <number from 0.0 to 10.0>, "reason": "<20 words max>"}
\end{PromptBox}

\begin{PromptBox}[label={prompt:ads-business-user-template}]{Advertising value user prompt template}
# Task
Score the candidate description for exactly one criterion.

# Criterion
DB advertising value: score how well the candidate description conveys the app's value for ADS RETRIEVAL and app discovery -- how well it would help an ads/discovery system surface this app to the right, high-intent users and represent its advertising relevance. Reward clear coverage of the app's core function, distinguishing features, and the concrete use-cases/audiences that make it discoverable and relevant for advertising and app discovery. Judge ONLY from the store metadata; unsupported or exaggerated claims are a fault, not a strength. You have no real engagement or feedback data.

# Scoring Scale
0 = unusable for this criterion, or mostly unsupported by the metadata
2 = severe problems on this criterion
5 = acceptable but generic, incomplete, or partly flawed
8 = strong on this criterion, grounded in the metadata
10 = excellent on this criterion, fully grounded, concrete, and criterion-perfect

Use any numeric score from 0.0 to 10.0. Use at most one decimal place.

# App Store Metadata
{app_metadata}

# Candidate Description
{candidate_description}

# Output
Return exactly one JSON object with keys "score" and "reason".
\end{PromptBox}

The fixed SFT checkpoint has recall@200 of $0.19977$. \Cref{tab:reward-source-seeds} reports the per-run values behind \Cref{tab:llm-reward}.

\begin{table}[ht]
\centering
\caption{Recall@200 at step 150 for reward-source controls. All arms use the same fixed SFT checkpoint and five seeds, differing only in their core reward.}
\label{tab:reward-source-seeds}
\begin{tabular}{@{}lccccc@{}}
\toprule
Reward source & 872 & 135 & 712 & 788 & 552 \\
\midrule
Text quality & 0.19849 & 0.20218 & 0.19630 & 0.19927 & 0.19763 \\
Retrieval quality & 0.20756 & 0.20401 & 0.20274 & 0.20497 & 0.20751 \\
Advertising value & 0.20388 & 0.20632 & 0.20681 & 0.20513 & 0.20282 \\
All dimensions & 0.19813 & 0.20567 & 0.20494 & 0.19961 & 0.20663 \\
Ecosystem feedback & 0.21927 & 0.22390 & 0.21852 & 0.22427 & 0.21846 \\
\bottomrule
\end{tabular}
\end{table}

\section{Transfer Across Dense Encoders}
\label{app:dense-encoder-transfer}

We reuse greedy profiles from the base checkpoint, the fixed SFT checkpoint, and the five RLEF checkpoints. For each evaluation encoder, we embed the same profiles and candidates, retrieve nearest neighbors, and recompute recall@200 on the full held-out seed pool, which contains the fixed sample used for the primary evaluation. The generator is never trained against these encoders. Because their embedding spaces and baseline recall differ, \Cref{tab:dense-encoder-full} reports only the within-encoder RLEF gain over SFT. With DRAMA, the fixed SFT checkpoint has recall@200 of $0.2106$ on this pool, compared with $0.1998$ on the primary sample. The absolute DRAMA gain is nearly the same on both sets ($+0.0211$), so the relative gain is $10.0\%$ here and $10.6\%$ in the primary result.

\begin{table}[ht]
\centering
\caption{Recall@200 transfer across dense encoders on the full held-out seed pool. Each encoder re-embeds the same profiles and candidates, and DRAMA supplies training rewards and serves as the recovery reference. Gains are five-run means of RLEF minus SFT, and relative gain divides the mean gain by the encoder's SFT recall. Absolute and relative recovery divide the encoder's mean absolute or relative gain by DRAMA's, and $\Delta/\sigma$ divides mean gain by across-run standard deviation.}
\label{tab:dense-encoder-full}
\begin{tabular}{@{}>{\raggedright\arraybackslash}p{0.28\textwidth}rrrrrc@{}}
\toprule
Encoder & RLEF gain & rel.\ gain & abs.\ rec. & rel.\ rec. & $\Delta/\sigma$ & \shortstack{positive\\runs} \\
\midrule
e5-large-v2~\citep{wang2022e5} & $+0.01675$ & $8.5\%$ & $80\%$ & $85\%$ & $8$ & 5/5 \\
embeddinggemma-300m~\citep{embeddinggemma} & $+0.01633$ & $6.6\%$ & $78\%$ & $66\%$ & $18$ & 5/5 \\
bge-m3~\citep{chen2024bgem3} & $+0.01516$ & $7.6\%$ & $72\%$ & $76\%$ & $36$ & 5/5 \\
mxbai-embed-large~\citep{mxbai2024} & $+0.01526$ & $6.9\%$ & $72\%$ & $69\%$ & $11$ & 5/5 \\
bge-large-en-v1.5~\citep{xiao2023cpack} & $+0.01475$ & $6.6\%$ & $70\%$ & $66\%$ & $18$ & 5/5 \\
multilingual-e5-large~\citep{wang2022e5} & $+0.01361$ & $6.6\%$ & $65\%$ & $66\%$ & $9$ & 5/5 \\
nomic-embed-v1.5~\citep{nussbaum2024nomic} & $+0.00956$ & $4.5\%$ & $45\%$ & $45\%$ & $11$ & 5/5 \\
qwen3-embedding-0.6b~\citep{qwen3embedding} & $+0.00879$ & $4.3\%$ & $42\%$ & $43\%$ & $14$ & 5/5 \\
mpnet-base-v2~\citep{song2020mpnet} & $+0.00863$ & $4.6\%$ & $41\%$ & $46\%$ & $12$ & 5/5 \\
\midrule
Training encoder (DRAMA~\citep{drama2025}) & $+0.02106$ & $10.0\%$ & $100\%$ & $100\%$ & $18$ & 5/5 \\
\bottomrule
\end{tabular}
\end{table}

RLEF improves recall for all nine transfer encoders in all five runs, yielding 45 positive comparisons across encoders and runs (\Cref{tab:dense-encoder-full}).

\end{document}

%% file: math_commands.tex
\usepackage{amsmath,amsfonts,bm}

\def\eqref#1{equation~\ref{#1}}

\def\1{\bm{1}}

\DeclareMathAlphabet{\mathsfit}{\encodingdefault}{\sfdefault}{m}{sl}
\SetMathAlphabet{\mathsfit}{bold}{\encodingdefault}{\sfdefault}{bx}{n}

